\documentclass{article} %
\usepackage{iclr2027_conference,times}

\usepackage{amsmath,amsfonts,bm}

\def\eqref#1{equation~\ref{#1}}

\def\1{\bm{1}}

\DeclareMathAlphabet{\mathsfit}{\encodingdefault}{\sfdefault}{m}{sl}
\SetMathAlphabet{\mathsfit}{bold}{\encodingdefault}{\sfdefault}{bx}{n}

\usepackage{amsthm}
\makeatletter
\newenvironment{rproof}[1][\proofname]{\par\pushQED{\qed}\normalfont\topsep2.51\p@\@plus6\p@\relax
  \trivlist\item[\hskip\labelsep\itshape#1\@addpunct{.}]\ignorespaces}{\popQED\endtrivlist\@endpefalse}
\makeatother

\usepackage{url}
\usepackage{graphicx}
\usepackage{wrapfig}
\usepackage{tabularx}
\usepackage{afterpage}
\usepackage{capt-of}
\usepackage{booktabs}
\usepackage{multirow}
\usepackage{tikz}
\usepackage{xcolor}
\usepackage{colortbl}
\usepackage{tcolorbox}
\usepackage{algorithm}
\usepackage{algpseudocode}
\usepackage{hyperref}%

\definecolor{sUni}{HTML}{64748B}    %
\definecolor{sMulti}{HTML}{0891B2}  %
\definecolor{sOmni}{HTML}{4285F4}   %
\definecolor{cYes}{HTML}{059669}    %
\definecolor{cNo}{HTML}{DC2626}     %
\definecolor{swOn}{HTML}{2563EB}    %
\definecolor{swOff}{HTML}{94A3B8}   %
\DeclareRobustCommand{\ttile}[2]{%
  \begin{tikzpicture}[baseline=-1.8pt,x=6pt,y=6pt,line width=0.3pt]
    \draw[rounded corners=1.35pt,fill=#1!14,draw=none]
         (-0.5,-0.5) rectangle (0.5,0.5);
    #2
  \end{tikzpicture}\hspace{0.35pt}}

\DeclareRobustCommand{\gYes}{\ttile{cYes}{%
  \draw[cYes,line width=0.5pt,line cap=round,line join=round]
       (-0.26,0.02) -- (-0.08,-0.20) -- (0.27,0.23);}}
\DeclareRobustCommand{\gNo}{\ttile{cNo}{%
  \draw[cNo,line width=0.5pt,line cap=round] (-0.20,-0.20) -- (0.20,0.20);
  \draw[cNo,line width=0.5pt,line cap=round] (-0.20,0.20) -- (0.20,-0.20);}}

\definecolor{bandTxt}{HTML}{EEF0FB}   %
\definecolor{bandKb}{HTML}{FDF1E6}    %
\definecolor{bandDoc}{HTML}{FBF3F7}   %
\definecolor{bandOmni}{HTML}{ECF6EE}  %
\definecolor{gainG}{HTML}{1B7F3B}     %
\definecolor{lossR}{HTML}{B4232A}     %
\newcommand{\sd}[1]{{\fontsize{5}{5}\selectfont\,$\pm$#1}}
\newcommand{\gain}[1]{{\fontsize{6}{6}\selectfont\color{gainG}\,(+#1)}}
\newcommand{\loss}[1]{{\fontsize{6}{6}\selectfont\color{lossR}\,($-$#1)}}
\newcommand{\sdS}[1]{{\fontsize{4}{4}\selectfont\,$\pm$#1}}
\newcommand{\gainS}[1]{{\fontsize{4.8}{4.8}\selectfont\color{gainG}\,(+#1)}}
\newcommand{\lossS}[1]{{\fontsize{4.8}{4.8}\selectfont\color{lossR}\,($-$#1)}}
\definecolor{capA}{HTML}{2A78D6}\definecolor{capC}{HTML}{C2570C}\definecolor{capM}{HTML}{6A4BAA}
\newcommand{\ctag}[2]{\leavevmode{\color{#1}\ttfamily\fontsize{7}{8}\selectfont[#2]}}
\newcommand{\car}[3]{\shortstack{\fontsize{6.2}{7}\selectfont #1\\%
  \fontsize{6.2}{7}\selectfont #2\\[1pt]#3}}   %
\newcommand{\abn}[2]{\shortstack{#1\\#2}}      %
\newcommand{\mn}[2]{\shortstack{#1\\#2}}       %
\definecolor{gBlueL}{HTML}{E8F0FE}\definecolor{gYellowL}{HTML}{FEEFE3}\definecolor{gGreenL}{HTML}{E6F4EA}

\title{OmniPlex-RL: Context Compaction for Native Omni-Modal Agentic Reinforcement Learning}

\author{{\bf Haoran Luo\textsuperscript{\rm 1}\textsuperscript{$\dagger$}, Shangyang Wu\textsuperscript{\rm 2}\textsuperscript{$*$}, Ziyue Zhu\textsuperscript{\rm 2},}\\
        {\bf Qika Lin\textsuperscript{\rm 3}, Jiapu Wang\textsuperscript{\rm 4}, Siqiang Luo\textsuperscript{\rm 1}, Luu Anh Tuan\textsuperscript{\rm 1,5}\textsuperscript{$*$}} \\
         \textsuperscript{1}Nanyang Technological University, Singapore\\
         \textsuperscript{2}Beijing University of Posts and Telecommunications\ \ \textsuperscript{3}National University of Singapore\\
         \textsuperscript{4}Nanjing University of Science and Technology\ \ \textsuperscript{5}VinUniversity\\
         {\small\texttt{haoran.luo@ntu.edu.sg, wushangyang@bupt.edu.cn, anhtuan.luu@ntu.edu.sg}}}

\iclrfinalcopy %
\begin{document}

\maketitle
{\renewcommand{\thefootnote}{$\dagger$}\footnotetext{Project lead.\quad\textsuperscript{$*$}Corresponding authors.\quad\textsuperscript{1}\url{https://github.com/LHRLAB/OmniPlex-RL}}}

\vspace{-1mm}

\begin{abstract}
Omni-modal agents answer questions from text corpora, knowledge bases, long documents and audio-video streams, reading their evidence natively as pixels, pages, frames and sound. Existing methods improve what such agents look at with active perception and reinforcement learning (RL) and what they keep with context compaction, but still face challenges in window saturation before the call budget, evidence lost to compaction, and credit assignment across folds. To address these challenges, we propose \textbf{OmniPlex-RL}, a native omni-modal agent trained by single-rollout RL. It introduces segments that compact the context before the context window fills, stores each observation in an omni-modal hypergraph memory with the call that re-opens its raw media, and trains each segment as its own sample under a per-modality moving batch baseline. On twelve text, multimodal and omni-modal benchmarks, five of them held out of training, OmniPlex-RL leads on all twelve with 27.0 average F1, outperforming the strongest of eight baselines by 4.5 F1 points. Our software and data are publicly available\textsuperscript{1}.
\end{abstract}

\section{Introduction}\label{sec:intro}

\setlength{\intextsep}{0pt}
\begin{wrapfigure}[17]{r}{0.5\textwidth}
\centering\setlength{\abovecaptionskip}{5pt}
\includegraphics[width=0.5\textwidth]{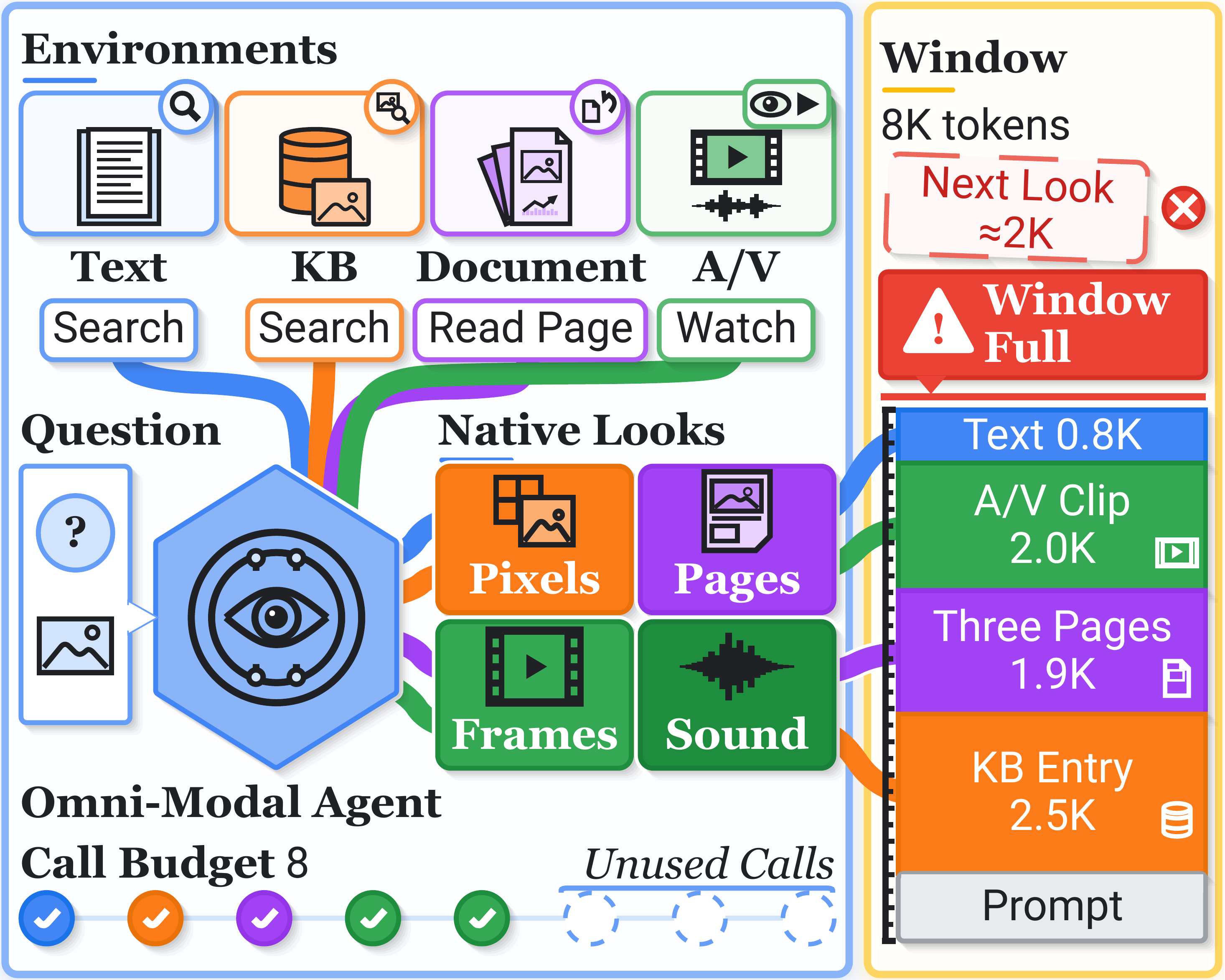}\par\nointerlineskip
\caption{A native omni-modal agent pays for each look it takes within its own context window.}
\label{fig:task}
\end{wrapfigure}
Omni-modal agents answer questions using evidence that may lie in a text corpus, a picture-rich knowledge
base, a hundred-page document or a long audio-video stream~\citep{OmniGAIA,VideoGAIA}. Within a
\emph{call budget}, i.e., a fixed number of calls per question, the agent searches, reads pages and also watches. We call each
tool call a \emph{look} and its result an \emph{observation}. The observations enter natively as pixels, pages,
frames and sound rather than transcripts, keeping their full perceptual detail. Yet each look costs context: roughly 2K tokens beyond text, against 0.8K for a text search (Figure~\ref{fig:task}).
\setlength{\intextsep}{12pt plus 2pt minus 2pt}%

Generally, existing methods improve \emph{what to look at} and \emph{what to keep}. First, agents with active perception plan
calls~\citep{OmniAgent-AG}, retrieve per round~\citep{OmniRAG-Agent}, zoom into intervals~\citep{OmniReasoner} or coordinate
sub-agents~\citep{Orchestra-o1}, mostly trained with GRPO-style reinforcement learning
(RL)~\citep{shao2024deepseekmath,OmniAgent-RL}. Second, context management summarizes or folds
trajectories~\citep{Context-Folding}, learns memory with RL~\citep{MemAct}, or stores multimodal experience as scripts
and text~\citep{Light-Omni,M3-Agent}.

\begin{figure}[t]
\centering\setlength{\abovecaptionskip}{3pt}
\includegraphics[width=\textwidth]{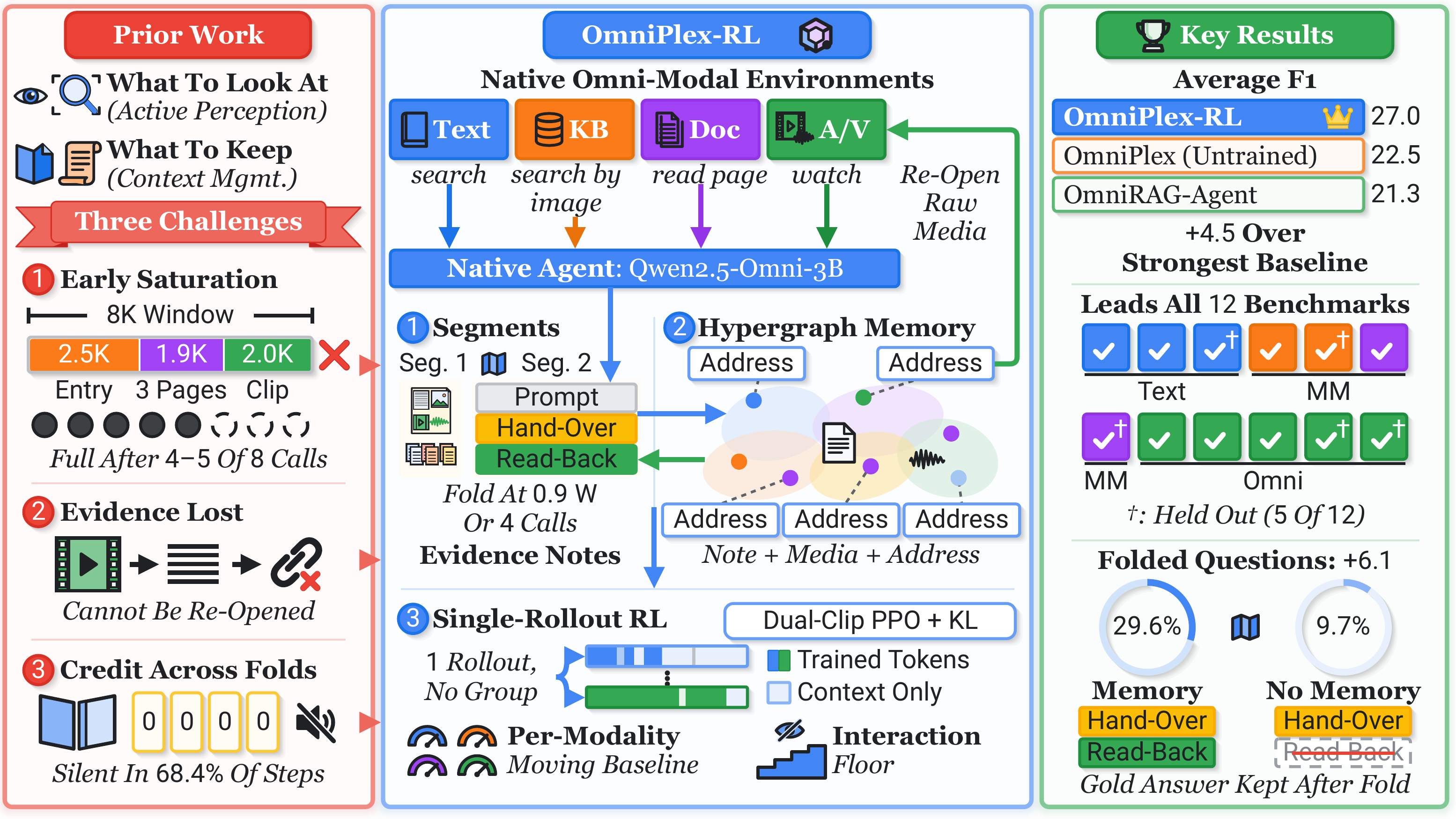}%
\caption{Overview of OmniPlex-RL: prior work and its three challenges (left), the segments, hypergraph memory and single-rollout RL that address them (middle), and key results (right). All methods share Qwen2.5-Omni-3B; OmniPlex-RL leads all twelve benchmarks at 27.0 average F1.}
\label{fig:overview}
\vspace{-0.8mm}
\end{figure}

However, current methods still face three key challenges (Figure~\ref{fig:overview}). \textbf{(i) Saturation before
the call budget.} A \emph{full-size look} takes as much as its tool allows, e.g.\ a three-page read of 1.9K tokens.
Beyond text, four or five such looks \emph{saturate} the 8K-token window, i.e.\ fill it with observations, while
some of the eight calls remain (Appendix~\ref{app:baselines}). The next observation then \emph{overflows}
the window and ends the episode early. \textbf{(ii) Evidence lost to compaction.} Existing agents
compact the context into text, scripts or time spans. A video frame turned into a sentence is cut
from its source~\citep{VERA}. \textbf{(iii) Credit across folds.} Compaction \emph{folds} a rollout into \emph{segments},
each in a new context window, so one concatenated sample trains tokens on unseen prefixes~\citep{MemAct}.
Group-based RL needs several costly rollouts per question. A group is \emph{silent} when all score alike:
every advantage is zero, leaving no learning signal, as seen in $68.4\%$ of OmniAgent-RL's training steps.

\setlength{\textfloatsep}{20pt}%
To address these challenges, we propose \textbf{OmniPlex-RL}, a native omni-modal agent trained by
single-rollout RL. First, for (i), we close a \textbf{segment} before the window saturates or every four calls,
after writing an \textbf{evidence note} for each media observation. Second, for (ii), we store each observation
in an \textbf{omni-modal hypergraph memory}, addressed by its call, so later segments re-open its raw media.
Third, for (iii), we train each segment on its own context with a \textbf{per-modality moving batch baseline},
which works with a single rollout, and an \textbf{interaction floor} against blind answers.

We experiment on twelve text, multimodal and omni-modal benchmarks, five held out, all methods sharing
Qwen2.5-Omni-3B~\citep{Qwen2.5-Omni}, data, window and call budget. OmniPlex-RL leads all twelve at 27.0
average F1, 4.5 above the strongest baseline and 5.7 above the strongest trained omni agent, and leads most
where it folds ($+6.1$), as its memory triples the gold answers kept per fold.

\section{Related Work}\label{sec:related}
We relate OmniPlex-RL to omni-modal agents and agent context management (see Appendix~\ref{app:related}).

\textbf{Omni-modal agents.}
Recent agents perceive actively: they plan where to look~\citep{OmniAgent-AG}, retrieve frames~\citep{OmniRAG-Agent}, zoom in~\citep{OmniReasoner}, delegate to sub-agents~\citep{Orchestra-o1} or distill observations into text~\citep{OmniAgent-RL}, while Light-Omni~\citep{Light-Omni} keeps a script and a latent state. Those trained with RL use several rollouts per prompt; OmniPlex-RL instead re-opens the raw observations from a hypergraph and trains on only one rollout per prompt.

\textbf{Agent context management.}
Text agents bound context by memory tiers~\citep{MemGPT}, compression~\citep{ACON} or
folding~\citep{Context-Folding}, or learn it via RL~\citep{MemAct}; MemexRL~\citep{MemexRL} and
VERA~\citep{VERA} keep text and images reachable. OmniPlex-RL brings both to omni-modal agents, re-opening
its compacted evidence as raw media.
\pagebreak

\setlength{\textfloatsep}{20pt plus 2pt minus 4pt}%
\begin{table}[t]
\centering
\caption{Comparison of the agents in Table~\ref{tab:main}, as ported (Appendix~\ref{app:baselines}). OmniAgent-AG/Orchestra-o1: text surrogates ($\Sigma^*$: text); OmniRAG-Agent/OmniReasoner: raw observations, never compacted; OmniAgent-RL/Light-Omni: textual or latent memory under group or raw-reward credit; OmniPlex-RL (Ours): addressed hypergraph units that re-open raw media, trained per segment.}
\vspace{2mm}
\label{tab:formal}
\footnotesize\setlength{\tabcolsep}{4pt}
\begin{tabularx}{\textwidth}{@{}l!{\vrule}X!{\vrule}X@{}}
\toprule
\textbf{Method} & \textbf{Context Carrier} & \textbf{Policy Optimisation} \\
\midrule
OmniAgent-AG & $\tilde o_t=\pi_0(\cdot\mid o_t,\mathrm{mode}_t)\in\Sigma^*$ & $\theta=\theta_0$ \\
\citep{OmniAgent-AG} & Self-calls turn each look into text. & Training-free, one call per step. \\
Orchestra-o1 & $\mathbf{s}_{t+1}=\mathbf{s}_t\oplus\operatorname{msg}(o_t)\in\Sigma^*$ & $\hat A_u=(R(u)-\bar R_{\mathrm{grp}})/\sigma_{\mathrm{grp}}$ \\
\citep{Orchestra-o1} & Reads messages of fresh sub-agents. & DA-GRPO on a rule-based rubric. \\
\midrule
OmniRAG-Agent & $\mathbf{s}_{t+1}=\mathbf{s}_t\oplus g_t\oplus o_t$ & $\hat A_u=(R(u)-\bar R)/\sqrt{V}$ \\
\citep{OmniRAG-Agent} & Keeps every retrieved frame and page. & Batch baseline, one call per round. \\
OmniReasoner & $\mathbf{s}=\mathbf{p}(x)\oplus g\oplus o_{\mathrm{zoom}}$ & $\hat A_u=(R(u)-\bar R)/\sqrt{V}$ \\
\citep{OmniReasoner} & A preview plus one time-anchored zoom. & Answer or zoom once, batch baseline. \\
\midrule
OmniAgent-RL & $m\leftarrow\pi_\theta(\cdot\mid m,o_t)\in\Sigma^*$ & $\hat A_{u,t}=\hat A_u\,\bar H_{u,t}/\bar H$ \\
\citep{OmniAgent-RL} & Rewrites a textual memory as it looks. & TAURA: entropy-scaled group advantage. \\
Light-Omni & $(\varsigma,\boldsymbol{\xi})\leftarrow\operatorname{consolidate}(\varsigma,\boldsymbol{\xi},o_t)$ & $\hat A_u=R(u)$ \\
\citep{Light-Omni} & An episodic script and a latent state. & Reward-weighted tuning, one rollout. \\
\midrule
\textbf{OmniPlex-RL} & $\mathcal{G}_k=(\mathcal{V}_k,\mathcal{F}_k)$,\ \ $\operatorname{addr}(f_t)=a_t$ & $\hat A_u=\operatorname{clip}\big((R(u)-\mu_d)/(\sigma_d+\delta)\big)$ \\
\textbf{(Ours)} & Hypergraph units re-open raw media. & Per-segment, per-modality baseline. \\
\bottomrule
\end{tabularx}
\end{table}

\section{Methodology: OmniPlex-RL}\label{sec:method}

\afterpage{\begin{figure}[t]
\centering\setlength{\abovecaptionskip}{3pt}
\includegraphics[width=\textwidth]{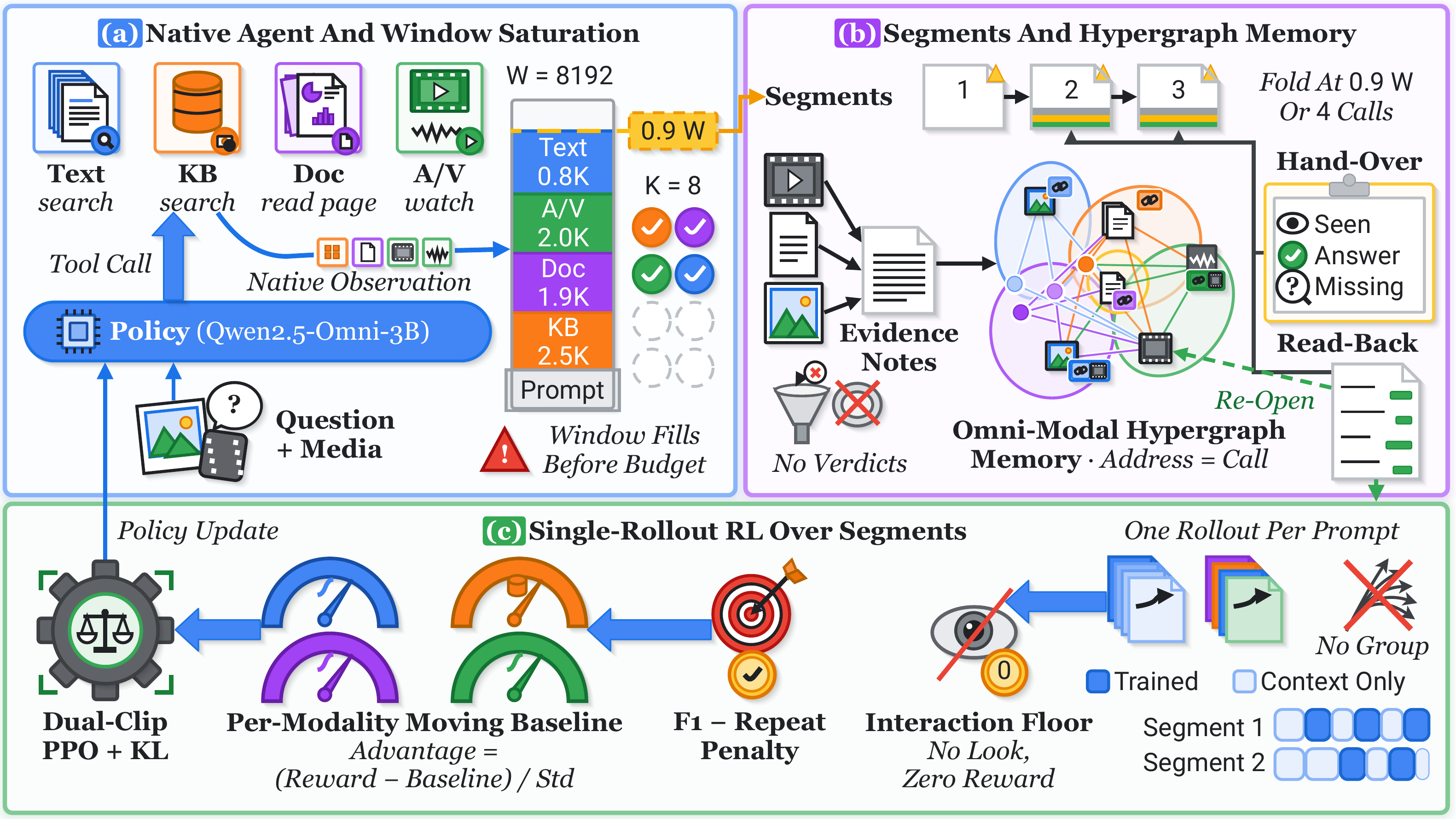}%
\caption{Framework of OmniPlex-RL: a native agent looks until its window saturates (\S\ref{sec:agent}), closes segments into an omni-modal hypergraph memory (\S\ref{sec:compact}), and learns via single-rollout RL (\S\ref{sec:rl}). Each segment closes at $0.9W$ or after four calls and trains under a per-modality moving baseline. The next segment opens with the hand-over and a read-back of the addressed units whose calls re-open their raw media; a rollout that answers without looking scores zero yet stays in the update.}
\label{fig:framework}
\end{figure}}

As Table~\ref{tab:formal} shows, prior omni-modal agents carry evidence across contexts as text, raw
observations or latent state. OmniPlex-RL (Figure~\ref{fig:framework}) instead pairs a native agent (\S\ref{sec:agent}) with
segments and an omni-modal hypergraph memory (\S\ref{sec:compact}), and is trained by single-rollout RL (\S\ref{sec:rl}; Algorithm~\ref{alg:omniplex}).

\subsection{Native agent and window saturation}\label{sec:agent}
We formalise the interaction loop and show that one context saturates before the call budget is spent.

\textbf{Interaction loop.}
A question $x$ with gold answers $\mathcal{Y}^\star$ is posed against an environment $\mathcal{E}$ with tools
$\mathcal{T}$: \texttt{search} returns five passages or knowledge-base entries with pictures (\texttt{search\_by\_image}
queries with the question's photograph), \texttt{read\_page} up to three rendered pages, and \texttt{watch} four
frames and up to $30$\,s of sound from at most $180$\,s of the stream. The policy $\pi_\theta$ with parameters
$\theta$ keeps one context $\mathbf{s}_t$ at turn $t$. It emits a response $g_t$, whose first tool call $a_t$ is
executed, and the observation $o_t$ is appended to the context exactly as the tool returns it, in its native modality:
\begin{equation}\label{eq:loop}
g_t\sim\pi_\theta(\cdot\mid\mathbf{s}_t),\quad
a_t=\operatorname{call}(g_t)\in\mathcal{T},\quad
o_t=\mathcal{E}(a_t),\quad
\mathbf{s}_{t+1}=\mathbf{s}_t\oplus g_t\oplus o_t,\quad
\mathbf{s}_1=\mathbf{p}(x),
\end{equation}
where $\oplus$ is concatenation and the prompt $\mathbf{p}(x)$ holds the instructions, tools, question and media. A response has at most $L{=}320$ tokens, and an episode at most $T_{\max}{=}16$ turns and
$K{=}8$ calls; it ends when the policy calls \texttt{finish} with its answer $\hat y$. A reply without a call is
reminded once and then read as the answer, an option letter answers a choice question at once, an
episode that ends without \texttt{finish} is asked once for its answer, and the question's photograph is first
described natively.

\textbf{Cost of a native look.}
We call each tool call $a_t$ a \emph{look} and what it returns, $o_t$, its \emph{observation}. Observations
enter as pixels, pages, frames and sound rather than transcripts, so a look is paid in the tokens it adds.
With $n_{\mathrm{txt}}(\mathbf{s})$ the text tokens of a context $\mathbf{s}$ and $\tau(\omega)$ the tokens of a medium $\omega$
in $\mathbf{s}$ (one per $28{\times}28$-pixel patch, $25$ per second of audio), the length $\ell$ of a context, the cost $c$ of a
call and the number $n_{\mathrm{fill}}$ of full-size looks that one context can hold within its window $W$ are
\begin{equation}\label{eq:cost}
\ell(\mathbf{s})=n_{\mathrm{txt}}(\mathbf{s})+\sum_{\omega\in\mathbf{s}}\tau(\omega),\qquad
c(a_t)=\ell(\mathbf{s}_{t+1})-\ell(\mathbf{s}_t),\qquad
n_{\mathrm{fill}}(x)=\left\lfloor\frac{W-\ell(\mathbf{p}(x))}{\underline{c}_{\mathcal{E}}}\right\rfloor,
\end{equation}
where $W{=}8192$ is the window, prompt included, and $\underline{c}_{\mathcal{E}}$ the least cost of a \emph{full-size
look}, a call taking as much as its tool allows. By Table~\ref{tab:cost}, a knowledge-base
search takes $2.5$K tokens and a three-page read $1.9$K, so $n_{\mathrm{fill}}\le5<K$ beyond text, while $0.8$K text
searches fit all $K$ calls in one window.

\textbf{Proposition 1.} \textit{A context holds at most $n_{\mathrm{fill}}(x)$ full-size native looks, so if $n_{\mathrm{fill}}(x)<K$, an agent that keeps looking at full size must stop or compact it with at least $K-n_{\mathrm{fill}}(x)$ calls still unspent.}
\begin{rproof}
We provide experimental results in Section~\ref{sec:rq-agent} and the full proof in Appendix~\ref{app:proof1}.
\end{rproof}

\subsection{Segments and omni-modal hypergraph memory}\label{sec:compact}
A saturated context is closed and a new one opened. As a frame turned into text loses
its source~\citep{VERA}, we fix when each context closes, what it keeps and what the next context reads back.

\textbf{Segments.}
A \emph{segment} is the part of a rollout that owns one context. With $N_t$ the calls made before turn $t$,
segment $k$, opened at turn $t_k$, closes once its window nears saturation or it has spent $C$ calls:
\begin{equation}\label{eq:close}
t_{k+1}=\min\Big\{\,t>t_k:\ \ \ell(\mathbf{s}_t)>\eta\,W\ \ \vee\ \ \big(N_t-N_{t_k}\ge C\big)\wedge\big(t-t_k\ge2\big)\wedge\big(N_t<K\big)\Big\},
\end{equation}
with $\eta{=}0.9$, leaving room for the hand-over, and $C{=}4$; inside a segment, Eq.~(\ref{eq:loop}) holds turn by turn.

\textbf{Evidence notes.}
Before a segment closes, the policy re-reads each of its media observations natively and writes an
\emph{evidence note}. With $\mathcal{O}_k$ the turns of segment $k$ whose observation carries media and $\bar x$
the question stem without its options, the note $z_t$ that the policy writes on turn $t\in\mathcal{O}_k$ is
\begin{equation}\label{eq:note}
\mathcal{O}_k=\big\{t:\ t_k\le t<t_{k+1},\ o_t\ \text{carries media}\big\},\qquad
\tilde z_t\sim\pi_\theta(\cdot\mid o_t,\bar x),\qquad
z_t=\operatorname{keep}(\tilde z_t),
\end{equation}
where $\operatorname{keep}$ drops sentences that state a verdict or restate an option, so a note records what
is shown.

\textbf{Omni-modal hypergraph memory.}
Each observation becomes a \emph{unit} of the segment's hypergraph $\mathcal{G}_k=(\mathcal{V}_k,\mathcal{F}_k)$ with nodes
$\mathcal{V}_k$ and hyperedges $\mathcal{F}_k$. A unit holds a text $z_t$ (the note, or a passage of a text search),
the images and audio $\mathcal{M}_t$ of $o_t$ as media nodes, and an \emph{address}, the call $a_t$ that produced
it. A local extractor $\operatorname{Ext}$ lifts the entities of $z_t$, and the unit becomes one $n$-ary hyperedge
\begin{equation}\label{eq:unit}
f_t=\operatorname{Ext}(z_t)\cup\mathcal{M}_t\in\mathcal{F}_k,\qquad
\operatorname{addr}(f_t)=a_t,\qquad
\mathcal{V}_k=\bigcup\nolimits_{f\in\mathcal{F}_k}f,
\end{equation}
so a picture, its caption and a spoken line stay one fact. An address is \emph{full} when it records all
arguments of its call, as for every \texttt{watch}, every \texttt{read\_page} and every search whose query fits in
$120$ characters. As $\mathcal{E}$ is deterministic, re-issuing a full address returns exactly the same raw media.

\textbf{Hand-over and read-back.}
A segment ends with the policy's \emph{hand-over} $h_k$ (what was seen, a best answer, what is missing),
and the successor opens from the prompt, $h_k$ and a read-back $\mathbf{b}_k$. With a unit-norm text encoder
$\phi$ and query $\mathbf{q}_k=\phi(x\oplus h_k)$, a hyperedge $f$ of an earlier hypergraph $\mathcal{G}_j$, $j\le k$, scores by its own similarity to $\mathbf{q}_k$ and the mean similarity of its entities nearest to $\mathbf{q}_k$
\begin{equation}\label{eq:succ}
\mathbf{s}_{t_{k+1}}=\mathbf{p}(x)\oplus h_k\oplus\mathbf{b}_k,\qquad
\operatorname{sc}(f)=\nu\,\big\langle\phi(f),\mathbf{q}_k\big\rangle+(1-\nu)\operatorname*{mean}_{v\in f\cap\mathcal{Q}_j}\big\langle\phi(v),\mathbf{q}_k\big\rangle,
\end{equation}
where $\mathcal{Q}_j\subseteq\mathcal{V}_j$ holds the $\kappa_v$ entities nearest to $\mathbf{q}_k$, candidates are the $\kappa_f$
hyperedges nearest to $\mathbf{q}_k$ and those incident to $\mathcal{Q}_j$, and $\nu$ weighs a hyperedge against its
entities (the first term alone if $f\cap\mathcal{Q}_j=\emptyset$). $\mathbf{b}_k$ renders the $\kappa_b$ highest-scoring units as evidence
lines that end in their addresses.

\textbf{Proposition 2.} \textit{While a call remains, re-issuing the full address of a media observation $o$ restores $o$ exactly, giving at least $I(Y;o\mid h_k)$ more mutual information with the answer $Y$ than $h_k$ alone.}
\begin{rproof}
Exact re-issue and the chain rule (Appendix~\ref{app:proof2}); \S\ref{sec:rq-compact} measures recoverability.
\end{rproof}

\subsection{Single-rollout RL over segments}\label{sec:rl}
Segments share no context, so a rollout trained as one concatenated sample would condition tokens on
prefixes they were never generated under~\citep{MemAct}. We train every segment on its own
context and replace the group baseline of GRPO~\citep{shao2024deepseekmath} with a moving batch baseline.

\textbf{Segment samples and reward.}
Each training prompt $x_u$ yields one rollout $u$ with segments \mbox{$k=1,\dots,S_u$}. Segment $k$ is one sample:
its tokens $\mathbf{w}^{u,k}$ are the segment's final context, and its loss positions $\mathcal{I}_{u,k}$ are those of its
own responses $g_t$, $t_k\le t<t_{k+1}$, so each trained token sees the prefix it was generated under. All
segments of $u$ share the terminal reward of the rollout
\begin{equation}\label{eq:reward}
R(u)=\mathbf{1}\big[N_{\mathcal{T}}(u)>0\big]\cdot\Big(\mathrm{F1}\big(\hat y_u,\mathcal{Y}^\star_u\big)-\min\big(\lambda\,N_{\mathrm{rep}}(u),\ \bar\lambda\big)\Big),
\end{equation}
where $\mathrm{F1}$ is the token-level F1 of the answer $\hat y_u$ against its best-matching gold answer, the
evaluation score of \S\ref{sec:setup}, $N_{\mathcal{T}}(u)$ counts the tool calls of $u$, and $N_{\mathrm{rep}}(u)$ its refused
repeats ($\lambda{=}0.02$, $\bar\lambda{=}0.1$). The indicator is the \emph{interaction floor}: a rollout that answers
without looking scores zero yet stays in the update. A first training reply that only names an option
is returned once to ask for a tool call.

\textbf{Per-modality moving batch baseline.}
One rollout per prompt leaves no group, so the batch sets the baseline. Each batch holds one environment
kind $d$ (text, knowledge base, document or stream). With $\bar R$ and $V$ the mean and variance of $R(u)$
over its rollouts, moving averages with decay $\gamma{=}0.9$ give every segment of $u$ the advantage, $R(u)$ normalised by the running statistics of kind $d$
\begin{equation}\label{eq:adv}
\mu_d\leftarrow\gamma\,\mu_d+(1-\gamma)\,\bar R,\quad
\sigma^2_d\leftarrow\gamma\,\sigma^2_d+(1-\gamma)\,V,\quad
\hat A_u=\operatorname{clip}\Big(\frac{R(u)-\mu_d}{\sigma_d+\delta},\,-\bar A,\,\bar A\Big),
\end{equation}
with $\sigma_d$ floored at $10^{-2}$, $\delta{=}10^{-6}$, bound $\bar A{=}5$, and $(\mu_d,\sigma^2_d)$ set by the first batch of
kind $d$. A batch that scores alike thus still moves the policy relative to the history of its kind, and one
baseline per kind keeps an easy text batch from setting the bar for a harder batch of long audio-video streams.

\textbf{Objective.}
Each trained token $w_i=w^{u,k}_i$, $i\in\mathcal{I}_{u,k}$, takes $\hat A_u$ in a dual-clip PPO
surrogate~\citep{schulman2017ppo} with a KL penalty to the untrained backbone $\pi_{\mathrm{ref}}=\pi_{\theta_0}$,
averaged over the $n_{\mathcal{B}}$ trained tokens of a mini-batch $\mathcal{B}$ of segments, so that every trained token counts equally in the loss:
\begin{equation}\label{eq:obj}
\begin{aligned}
\mathcal{J}(\theta)&=\frac{1}{n_{\mathcal{B}}}\sum_{(u,k)\in\mathcal{B}}\ \sum_{i\in\mathcal{I}_{u,k}}\Big[\psi_i-\beta\big(\exp(\Delta_i)-\Delta_i-1\big)\Big],\qquad
n_{\mathcal{B}}=\sum_{(u,k)\in\mathcal{B}}|\mathcal{I}_{u,k}|,\\
\psi_i&=\max\Big(\min\big(\rho_i\hat A_u,\ \operatorname{clip}(\rho_i,1{-}\epsilon,1{+}\epsilon)\,\hat A_u\big),\ \zeta\min(\hat A_u,0)\Big),
\end{aligned}
\end{equation}
where $\rho_i$ is the probability ratio of $\pi_\theta$ to the rollout policy $\pi_{\theta_{\mathrm{old}}}$ and $\Delta_i$ the
log-ratio of $\pi_{\mathrm{ref}}$ to $\pi_\theta$, both on $w_i$ given $\mathbf{w}^{u,k}_{<i}$, with clip range $\epsilon{=}0.2$, dual-clip
bound $\zeta{=}3$ and the KL weight $\beta{=}0.01$.

\begin{table}[t]
\centering
\caption{\parfillskip=0pt %
Main results: token F1, mean $\pm$ half-range over three evaluation runs, one backbone
(Qwen2.5-Omni-3B) trained once on one training set; $\dagger$: held out. Under each name: memory
carrier and whether it compacts (\gYes/\gNo). \underline{Underlined}: best baseline; green: gain over
it; $^\ddagger$: see \S\ref{sec:mainres}.}
\label{tab:main}
\vspace{2mm}
\setlength{\tabcolsep}{2.4pt}
\resizebox{\textwidth}{!}{\small
\begin{tabular}{l c cc ccccc !{\vrule width 0.7pt} c}
\toprule
& \textbf{Base}
& \multicolumn{2}{c}{\textbf{Training-free}}
& \multicolumn{5}{c}{\textbf{Trained omni agents}}
& \\
\cmidrule(lr){2-2}\cmidrule(lr){3-4}\cmidrule(lr){5-9}
\textbf{Benchmark}
& \mn{Qwen2.5-}{Omni-3B} & \mn{OmniAgent-}{AG} & \mn{}{\textbf{OmniPlex}}
& \mn{OmniRAG-}{Agent} & \mn{Orchestra-}{o1$^\ddagger$} & \mn{OmniAgent-}{RL}
& \mn{Light-}{Omni} & \mn{Omni-}{Reasoner}
& \mn{\textbf{OmniPlex-}}{\textbf{RL}} \\
& \car{no}{memory}{\gNo} & \car{raw}{video}{\gNo} & \car{native}{replay}{\gYes}
& \car{frames}{+ audio}{\gNo} & \car{sub-agent}{messages}{\gNo} & \car{textual}{memory}{\gYes}
& \car{script}{+ latent}{\gYes} & \car{time}{spans}{\gNo}
& \car{\textbf{native}}{\textbf{replay}}{\gYes} \\
\midrule
\rowcolor{bandTxt} BC-Plus & 0.9\sd{0.0} & 5.3\sd{0.3} & \underline{6.1}\sd{1.7} & 5.6\sd{0.9} & 4.1\sd{0.7} & 4.8\sd{1.1} & 4.0\sd{0.8} & 4.1\sd{0.7} & \textbf{7.1}\sd{1.1}\gain{1.00} \\
\rowcolor{bandTxt} HotpotQA & 6.7\sd{0.0} & 26.6\sd{0.2} & \underline{27.7}\sd{4.1} & 20.2\sd{1.3} & 24.2\sd{3.1} & 27.1\sd{3.2} & 27.2\sd{0.2} & 18.7\sd{0.8} & \textbf{32.5}\sd{1.6}\gain{4.77} \\
\rowcolor{bandTxt} MuSiQue$^\dagger$ & 1.1\sd{0.0} & 7.8\sd{0.2} & \underline{8.5}\sd{0.6} & 4.8\sd{0.4} & 3.0\sd{0.4} & 5.4\sd{0.8} & 5.7\sd{1.1} & 5.7\sd{0.5} & \textbf{10.4}\sd{0.8}\gain{1.90} \\
\cmidrule(l{2pt}r{2pt}){1-10}
\rowcolor{bandKb} E-VQA & 3.7\sd{0.2} & 10.1\sd{0.4} & 2.5\sd{1.4} & 5.3\sd{1.2} & 2.8\sd{0.4} & 9.9\sd{1.2} & 1.5\sd{1.1} & \underline{13.3}\sd{3.5} & \textbf{15.0}\sd{2.9}\gain{1.73} \\
\rowcolor{bandKb} InfoSeek$^\dagger$ & 0.5\sd{0.0} & 17.8\sd{0.1} & 14.5\sd{3.4} & 10.5\sd{0.4} & 18.7\sd{1.4} & \underline{24.1}\sd{1.0} & 12.4\sd{0.7} & 19.3\sd{2.6} & \textbf{25.6}\sd{0.3}\gain{1.53} \\
\rowcolor{bandDoc} LongDocURL & 5.7\sd{0.4} & 14.3\sd{0.5} & \underline{25.1}\sd{2.9} & 23.5\sd{0.7} & 23.5\sd{4.7} & 12.0\sd{1.9} & 22.8\sd{1.0} & 12.9\sd{1.8} & \textbf{25.9}\sd{0.7}\gain{0.80} \\
\rowcolor{bandDoc} MMLB-Doc$^\dagger$ & 4.4\sd{0.1} & 9.5\sd{1.1} & \underline{12.8}\sd{1.8} & 9.9\sd{1.0} & 12.7\sd{1.7} & 6.5\sd{1.2} & 11.5\sd{1.5} & 6.5\sd{0.7} & \textbf{15.4}\sd{1.3}\gain{2.60} \\
\cmidrule(l{2pt}r{2pt}){1-10}
\rowcolor{bandOmni} OVBench & 25.3\sd{0.8} & 26.5\sd{2.0} & 27.3\sd{2.3} & 27.4\sd{1.9} & 28.1\sd{1.2} & \underline{28.1}\sd{0.8} & 24.8\sd{2.0} & 18.9\sd{2.1} & \textbf{30.2}\sd{1.9}\gain{2.10} \\
\rowcolor{bandOmni} Daily-Omni & 35.2\sd{0.0} & 47.7\sd{3.9} & 52.3\sd{1.2} & \underline{55.5}\sd{1.6} & 52.1\sd{2.3} & 50.3\sd{2.3} & 51.6\sd{4.2} & 47.2\sd{3.2} & \textbf{57.3}\sd{3.1}\gain{1.80} \\
\rowcolor{bandOmni} FineVideo & 2.7\sd{0.0} & 21.6\sd{0.8} & 22.6\sd{2.2} & \underline{26.3}\sd{0.6} & 16.7\sd{1.5} & 21.3\sd{1.6} & 10.1\sd{1.3} & 22.1\sd{1.1} & \textbf{29.6}\sd{0.4}\gain{3.27} \\
\rowcolor{bandOmni} LVOBench$^\dagger$ & 27.1\sd{0.3} & 17.5\sd{2.7} & \underline{28.4}\sd{5.0} & 28.1\sd{0.8} & 28.4\sd{3.9} & 23.2\sd{0.3} & 26.3\sd{1.2} & 17.4\sd{2.2} & \textbf{31.5}\sd{2.8}\gain{3.13} \\
\rowcolor{bandOmni} WorldSense$^\dagger$ & 24.2\sd{0.0} & 25.5\sd{2.0} & \underline{42.2}\sd{0.8} & 38.5\sd{2.3} & 39.8\sd{3.2} & 40.1\sd{3.1} & 38.5\sd{1.1} & 30.3\sd{1.6} & \textbf{43.8}\sd{1.9}\gain{1.57} \\
\midrule
\textit{Avg.} Text & 2.9\sd{0.0} & 13.2\sd{0.2} & \underline{14.1}\sd{1.7} & 10.2\sd{0.6} & 10.4\sd{0.8} & 12.5\sd{0.5} & 12.3\sd{0.1} & 9.5\sd{0.2} & \textbf{16.7}\sd{0.3}\gain{2.56} \\
\textit{Avg.} MM & 3.6\sd{0.1} & 12.9\sd{0.1} & 13.7\sd{1.3} & 12.3\sd{0.6} & \underline{14.4}\sd{1.0} & 13.1\sd{0.4} & 12.0\sd{0.5} & 13.0\sd{2.0} & \textbf{20.5}\sd{0.9}\gain{6.04} \\
\textit{Avg.} Omni & 22.9\sd{0.2} & 27.8\sd{0.2} & 34.6\sd{0.8} & \underline{35.2}\sd{0.3} & 33.0\sd{1.7} & 32.6\sd{0.8} & 30.3\sd{0.8} & 27.2\sd{1.4} & \textbf{38.5}\sd{1.0}\gain{3.31} \\
\textbf{Avg.} \textbf{All} & 11.5\sd{0.1} & 19.2\sd{0.1} & \underline{22.5}\sd{0.7} & 21.3\sd{0.3} & 21.2\sd{1.1} & 21.1\sd{0.2} & 19.7\sd{0.5} & 18.0\sd{0.3} & \textbf{27.0}\sd{0.3}\gain{4.51} \\
\bottomrule
\end{tabular}}
\end{table}

\textbf{Proposition 3.} \textit{With one rollout per prompt, a group baseline zeroes all advantages, while past the first batch of kind $d$ the moving batch baseline does so only if every reward equals the prior $\mu_d$.}
\begin{rproof}
We provide experimental results in Section~\ref{sec:rq-credit} and the full proof in Appendix~\ref{app:proof3}.
\end{rproof}

\setlength{\textfloatsep}{7pt plus 2pt minus 1pt}

\section{Experiments}

\looseness=-1
We answer nine research questions. \textbf{RQ1:} Does OmniPlex-RL beat prior omni agents?
\textbf{RQ2:} Does each component help? \textbf{RQ3--5:} Do native looks, hypergraph memory
and single-rollout RL behave as Propositions~1--3 state? \textbf{RQ6:} Are the gains robust? \textbf{RQ7:} What
interaction do they cost? \textbf{RQ8:} Do they hold under controlled checks? \textbf{RQ9:} How does
OmniPlex-RL answer where baselines fail?

\subsection{Experimental Setup}\label{sec:setup}

\textbf{Datasets and Evaluation Metrics.}
We evaluate on twelve benchmarks (Appendix~\ref{app:data}; $\dagger$: held out of training). \emph{Text}:
BC-Plus~\citep{browsecompplus}, HotpotQA~\citep{hotpotqa}, MuSiQue$^\dagger$~\citep{musique}; \emph{MM}: knowledge
bases E-VQA~\citep{evqa}, InfoSeek$^\dagger$~\citep{infoseek} and documents LongDocURL~\citep{longdocurl},
MMLB-Doc$^\dagger$~\citep{mmlongbenchdoc}; \emph{Omni}: audio-video streams OVBench~\citep{omnivideobench},
Daily-Omni~\citep{dailyomni}, FineVideo~\citep{finevideo}, LVOBench$^\dagger$~\citep{lvomnibench},
WorldSense$^\dagger$~\citep{worldsense}. The metric is token-level F1 (\%) against the best-matching gold answer,
which is also the reward's task term (Appendix~\ref{app:protocol}).

\textbf{Baselines and Ablations.}
We compare the bare Qwen2.5-Omni-3B, the training-free OmniAgent-AG and OmniPlex (our loop, untrained), and
five trained omni agents, OmniRAG-Agent, Orchestra-o1, OmniAgent-RL, Light-Omni and OmniReasoner, each ported
and retrained on our data (Appendix~\ref{app:baselines}). Six ablations each remove one component of
\S\ref{sec:method}, three at inference and three in training.

\textbf{Implementation Details.}
All columns share the Qwen2.5-Omni-3B thinker, $W{=}8192$, $K{=}8$, $T_{\max}{=}16$ and $L{=}320$
(\S\ref{sec:agent}). Trained columns use LoRA ($r{=}64$, $\alpha{=}128$) at learning rate $2{\times}10^{-5}$
under one early-stopping rule. OmniPlex-RL takes one rollout for each of 8 prompts per step, up to 80 steps,
on four NVIDIA RTX 6000 Ada GPUs (Appendix~\ref{app:bl-ours}), evaluated as in Appendix~\ref{app:protocol}.

\subsection{Main Results (RQ1)}\label{sec:mainres}

As shown in Table~\ref{tab:main}, OmniPlex-RL leads all twelve suites with $27.0$ average F1, $4.5$ above the
strongest baseline, and the best baseline varies by suite (OmniPlex on seven, OmniAgent-RL and OmniRAG-Agent on
two each, OmniReasoner on one). \textbf{The margin is widest where a look costs most:} $+6.0$ on MM vs.\ $+2.6$ on Text and
$+3.3$ on Omni. \textbf{The native loop and RL both contribute:} untrained, OmniPlex is that baseline, above every
trained omni agent ($22.5$ vs.\ ${\le}21.3$), and RL adds $+2.6$, $+6.8$ and $+3.9$ on Text, MM and Omni. $^\ddagger$Our port scores its rubric by rule (Appendix~\ref{app:bl-trained}).

\setlength{\intextsep}{0pt}
\begin{table}[t]
\centering
\caption{Ablations: inference-time (the trained checkpoint with one component off) and training-time
(a changed objective); rows and protocol are as in Table~\ref{tab:main}; brackets: the difference from Full.}
\label{tab:ablation}
\vspace{2mm}
\setlength{\tabcolsep}{1.75pt}
{\footnotesize\renewcommand{\arraystretch}{0.93}\let\sd\sdS\let\loss\lossS\let\gain\gainS
\begin{tabular}{l c !{\vrule width 0.7pt} ccc ccc}
\toprule
& \textbf{Full}
& \multicolumn{3}{c}{\textbf{Inference-time: one component off}}
& \multicolumn{3}{c}{\textbf{Training-time: a changed objective}} \\
\cmidrule(lr){2-2}\cmidrule(lr){3-5}\cmidrule(lr){6-8}
\textbf{Benchmark}
& \mn{\textbf{OmniPlex-}}{\textbf{RL}}
& \abn{w/o}{compaction} & \abn{w/o hyper-}{graph mem.} & \abn{w/o}{coordinates}
& \abn{w/o segment}{credit} & \abn{w/o batch}{baseline} & \abn{w/o interact.}{floor} \\
\midrule
\rowcolor{bandTxt} BC-Plus & \textbf{7.1}\sd{1.1} & \underline{6.7}\sd{1.6}\loss{0.43} & 5.8\sd{0.0}\loss{1.33} & 5.1\sd{1.5}\loss{2.00} & 5.2\sd{1.0}\loss{1.87} & 4.4\sd{0.2}\loss{2.70} & 1.7\sd{0.1}\loss{5.37} \\
\rowcolor{bandTxt} HotpotQA & \textbf{32.5}\sd{1.6} & 29.8\sd{3.1}\loss{2.73} & 29.8\sd{1.4}\loss{2.73} & 27.7\sd{2.0}\loss{4.83} & 16.9\sd{3.3}\loss{15.63} & \underline{30.4}\sd{2.6}\loss{2.10} & 7.3\sd{0.1}\loss{25.17} \\
\rowcolor{bandTxt} MuSiQue$^\dagger$ & \textbf{10.4}\sd{0.8} & 7.9\sd{0.8}\loss{2.43} & \underline{9.6}\sd{0.5}\loss{0.80} & 7.3\sd{0.2}\loss{3.10} & 5.3\sd{0.2}\loss{5.03} & 4.2\sd{0.7}\loss{6.20} & 3.7\sd{0.0}\loss{6.63} \\
\cmidrule(l{2pt}r{2pt}){1-8}
\rowcolor{bandKb} E-VQA & \textbf{15.0}\sd{2.9} & 13.6\sd{1.7}\loss{1.37} & 14.0\sd{2.5}\loss{1.03} & 13.2\sd{0.6}\loss{1.83} & 13.6\sd{1.4}\loss{1.43} & 13.9\sd{3.9}\loss{1.07} & \underline{15.4}\sd{0.4}\gain{0.43} \\
\rowcolor{bandKb} InfoSeek$^\dagger$ & \textbf{25.6}\sd{0.3} & 23.6\sd{2.4}\loss{2.07} & 25.2\sd{1.9}\loss{0.43} & 25.1\sd{3.2}\loss{0.57} & \underline{25.9}\sd{2.8}\gain{0.30} & 17.1\sd{0.6}\loss{8.57} & 4.7\sd{0.5}\loss{20.97} \\
\rowcolor{bandDoc} LongDocURL & \textbf{25.9}\sd{0.7} & 16.2\sd{2.5}\loss{9.67} & 15.9\sd{2.0}\loss{10.00} & 25.4\sd{2.1}\loss{0.50} & 26.6\sd{3.2}\gain{0.73} & \underline{28.0}\sd{2.1}\gain{2.13} & 7.9\sd{0.5}\loss{17.97} \\
\rowcolor{bandDoc} MMLB-Doc$^\dagger$ & \textbf{15.4}\sd{1.3} & 11.6\sd{1.1}\loss{3.77} & 9.1\sd{2.2}\loss{6.33} & \underline{15.6}\sd{2.3}\gain{0.20} & 10.1\sd{0.9}\loss{5.27} & 15.3\sd{1.2}\loss{0.07} & 1.8\sd{0.1}\loss{13.57} \\
\cmidrule(l{2pt}r{2pt}){1-8}
\rowcolor{bandOmni} OVBench & \textbf{30.2}\sd{1.9} & 28.6\sd{2.7}\loss{1.57} & 29.7\sd{1.9}\loss{0.53} & \underline{30.7}\sd{2.7}\gain{0.50} & 30.5\sd{2.3}\gain{0.27} & \underline{30.7}\sd{0.8}\gain{0.50} & 26.9\sd{1.9}\loss{3.30} \\
\rowcolor{bandOmni} Daily-Omni & \textbf{57.3}\sd{3.1} & 56.3\sd{1.1}\loss{1.00} & 55.2\sd{4.3}\loss{2.03} & \underline{56.5}\sd{1.9}\loss{0.77} & 54.4\sd{0.4}\loss{2.83} & 54.4\sd{1.2}\loss{2.83} & 50.8\sd{2.7}\loss{6.47} \\
\rowcolor{bandOmni} FineVideo & \textbf{29.6}\sd{0.4} & 27.2\sd{0.6}\loss{2.40} & 28.5\sd{0.7}\loss{1.03} & \underline{30.8}\sd{2.2}\gain{1.20} & 23.1\sd{1.3}\loss{6.47} & 26.1\sd{1.4}\loss{3.47} & 17.6\sd{0.3}\loss{12.00} \\
\rowcolor{bandOmni} LVOBench$^\dagger$ & \textbf{31.5}\sd{2.8} & 27.6\sd{1.5}\loss{3.93} & 28.9\sd{0.8}\loss{2.63} & 30.2\sd{1.2}\loss{1.33} & 29.7\sd{2.3}\loss{1.87} & \underline{30.5}\sd{5.1}\loss{1.07} & 29.4\sd{7.0}\loss{2.10} \\
\rowcolor{bandOmni} WorldSense$^\dagger$ & \textbf{43.8}\sd{1.9} & 43.0\sd{1.1}\loss{0.80} & 42.2\sd{3.2}\loss{1.60} & 42.7\sd{3.1}\loss{1.03} & 40.3\sd{0.4}\loss{3.43} & \underline{45.8}\sd{1.6}\gain{2.07} & 41.7\sd{2.8}\loss{2.07} \\
\midrule
\textit{Avg.} Text & \textbf{16.7}\sd{0.3} & 14.8\sd{0.3}\loss{1.87} & \underline{15.0}\sd{0.6}\loss{1.62} & 13.3\sd{0.2}\loss{3.31} & 9.1\sd{1.4}\loss{7.51} & 13.0\sd{0.6}\loss{3.67} & 4.3\sd{0.1}\loss{12.39} \\
\textit{Avg.} MM & \textbf{20.5}\sd{0.9} & 16.3\sd{0.4}\loss{4.22} & 16.0\sd{1.2}\loss{4.45} & \underline{19.8}\sd{0.6}\loss{0.67} & 19.1\sd{1.9}\loss{1.42} & 18.6\sd{0.5}\loss{1.89} & 7.5\sd{0.2}\loss{13.02} \\
\textit{Avg.} Omni & \textbf{38.5}\sd{1.0} & 36.5\sd{0.7}\loss{1.94} & 36.9\sd{1.1}\loss{1.57} & \underline{38.2}\sd{1.0}\loss{0.29} & 35.6\sd{0.8}\loss{2.87} & 37.5\sd{0.8}\loss{0.96} & 33.3\sd{1.3}\loss{5.19} \\
\textbf{Avg.} \textbf{All} & \textbf{27.0}\sd{0.3} & 24.3\sd{0.4}\loss{2.68} & 24.5\sd{0.4}\loss{2.54} & \underline{25.8}\sd{0.5}\loss{1.17} & 23.5\sd{1.1}\loss{3.54} & 25.1\sd{0.2}\loss{1.95} & 17.4\sd{0.5}\loss{9.60} \\
\bottomrule
\end{tabular}}
\end{table}

\subsection{Ablation Study (RQ2)}\label{sec:abl}
\setlength{\textfloatsep}{7pt plus 2pt minus 1pt}\setlength{\abovecaptionskip}{5pt}\setlength{\intextsep}{0pt}

As shown in Table~\ref{tab:ablation}, removing any component lowers Avg.~All and every group average
(Appendix~\ref{app:bl-abl}). Inference-time ablations switch one component off in the trained checkpoint, and
training-time ablations retrain from the backbone with one term of \S\ref{sec:rl} changed. At inference,
compaction, the memory and the coordinates cost $2.68$, $2.54$ and $1.17$, the first two most on documents
(compaction $9.67$ and the memory $10.00$ on LongDocURL, $3.77$ and $6.33$ on MMLB-Doc) and on folded questions
(\S\ref{sec:rq-compact}), the coordinates most on multi-hop text ($4.83$ on HotpotQA, $3.10$ on MuSiQue). In training, the interaction floor, segment-level credit and the batch baseline cost
$9.60$, $3.54$ and $1.95$, segment-level credit most on HotpotQA ($15.63$) and FineVideo ($6.47$), the batch
baseline most on InfoSeek ($8.57$) and MuSiQue ($6.20$); without the floor, the
policy soon stops looking (\S\ref{sec:rq-credit}), HotpotQA loses $25.17$, InfoSeek $20.97$ and LongDocURL $17.97$, and
Avg.~MM drops from $20.5$ to only $7.5$, the largest drop of any of the six ablations in Table~\ref{tab:ablation} (per suite in
Appendix~\ref{app:exp-main}).

\subsection{Analysis of What One Look Costs (RQ3)}\label{sec:rq-agent}

\begin{wrapfigure}[15]{l}{0.55\textwidth}
\centering\setlength{\abovecaptionskip}{3pt}%
\includegraphics[width=0.55\textwidth]{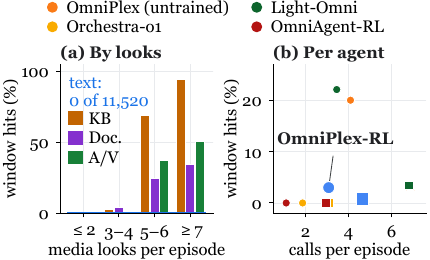}\par\nointerlineskip
\caption{Window hits (\%) (a) by media looks and (b) by calls per agent (circles: KB, squares: documents).}
\label{fig:rq3}
\end{wrapfigure}
As shown in Figure~\ref{fig:rq3} and Table~\ref{tab:cost}, we compare the cost of one native look, a call that
returns page images, a knowledge-base entry with its picture, or frames with sound, with Proposition~1's bound
$n_{\mathrm{fill}}$, and count window hits, episodes whose context reaches $W{=}8{,}192$ tokens, over the
$46{,}080$ episodes run in our loop. \textbf{The window, not the budget, binds beyond text:} a text passage costs
$819$ tokens, so
$n_{\mathrm{fill}}{=}11>K$ and none of the $11{,}520$ text episodes hits the window, but a knowledge-base, document
or stream look costs $1{,}904$--$2{,}458$ tokens, so $n_{\mathrm{fill}}\le5<K$ and, by Proposition~1, a full-size
agent stops or compacts with at least three calls unspent: the window is almost never reached below
$n_{\mathrm{fill}}$ looks but in $27.2$--$63.4\%$ of episodes from then on (Figure~\ref{fig:rq3}a). Over the full
budget, $\ell(\mathbf{p})+K\underline{c}_{\mathcal{E}}$ exceeds $W$ by $47$--$86\%$ beyond text, so a full-size
context fills before the call budget is spent, while eight text searches stay at $73\%$ of it, so only media
looks fill the context window (Appendix~\ref{app:exp-look}).

\pagebreak
\begin{wraptable}[8]{r}{0.55\textwidth}
\centering\setlength{\abovecaptionskip}{0pt}
\caption{Median tokens of one look, its bound $n_{\mathrm{fill}}$, and window hits (\%) below and from
$n_{\mathrm{fill}}$ media looks on.}
\label{tab:cost}
\vspace{2mm}
{\small\setlength{\tabcolsep}{2.2pt}
\begin{tabularx}{\linewidth}{@{\hspace{2pt}}l *{4}{>{\centering\arraybackslash}X}@{}}
\toprule
\rowcolor{gBlueL}\textbf{Look} & \textbf{Tok.} & $n_{\mathrm{fill}}$ & $<n_{\mathrm{fill}}$ & $\ge n_{\mathrm{fill}}$ \\
\midrule
Text passage & 819 & 11 & 0.0 & never \\
\rowcolor{gYellowL} KB entry + photo & 2458 & 4 & 0.0 & 63.4 \\
\rowcolor{gYellowL} Three-page read & 1904 & 5 & 0.6 & 27.2 \\
\rowcolor{gYellowL} A/V window, 180\,s & 1969 & 4 & 0.0 & 45.1 \\
\bottomrule
\end{tabularx}}
\end{wraptable}
\textbf{Segments keep OmniPlex-RL under it:} with $3.1$ knowledge-base, $4.6$ document and $1.3$ stream calls per
episode, only $3.0\%$, $0.8\%$ and $0.4\%$ of its episodes reach it, as a segment closes after $C{=}4$ calls or at
$0.9W$; Light-Omni, which compacts into a script, still reaches it in $22.1\%$ of its knowledge-base episodes
(see Figure~\ref{fig:rq3}b).

\subsection{Analysis of What Survives Compaction (RQ4)}\label{sec:rq-compact}

As shown in Figure~\ref{fig:rq4}, the $1{,}536$ questions split into $166$ that OmniPlex-RL folds on (in at least two
of three runs) and $1{,}370$ others. \textbf{The lead is widest where a context is compacted:} $+6.1$ over the
strongest baseline on folded questions vs.\ $+4.3$ elsewhere, where the six other carriers of Table~\ref{tab:main}
stay within $8.67$--$15.33$ F1 (a); removing compaction, the memory or the coordinates
costs $9.0$, $9.8$ and $4.0$ there, at most $1.9$ elsewhere (b). \textbf{The hypergraph carries what a hand-over
drops:} a short gold answer (${\le}6$ words) reaches the successor's opening context after $29.6\%$ of folds with the
memory, $9.7\%$ without (c) and $40.6\%$ vs.\ $13.3\%$ on documents; each read-back line ends in the call that
produced it, so the successor can re-open its source with one call, as Proposition~2 requires (d).

{\setlength{\intextsep}{5pt plus 2pt minus 2pt}%
\begin{figure}[h]
\centering
\includegraphics[width=\textwidth]{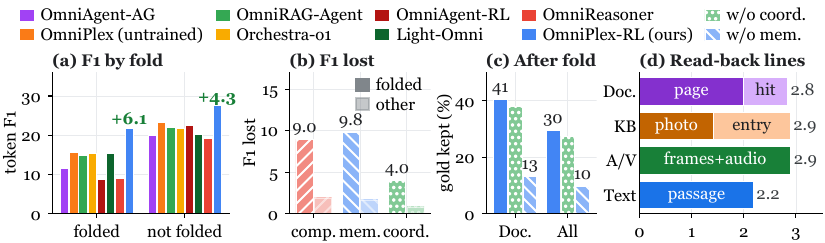}\par\nointerlineskip
\caption{What survives compaction: (a) F1 by fold; (b) F1 lost; (c) gold kept; (d) read-back lines.}
\label{fig:rq4}
\end{figure}\par}

\subsection{Analysis of Credit under a Single Rollout (RQ5)}\label{sec:rq-credit}

As shown in Figure~\ref{fig:rq5}, \textbf{the per-modality moving batch baseline leaves no step without signal:} no
OmniPlex-RL step has all-zero advantages, while group baselines zero out $15.8$--$68.4\%$ of the steps of four of the
five trained baselines (a). \textbf{Per-segment samples train each token on the prefix it saw:} the train-rollout gap
is $0.10$ nats vs.\ $2.03$ for one concatenated sample (b), and the policy keeps looking ($3.51$ calls per rollout
on average), but stops by step $27$ without the interaction floor (c).

{\setlength{\intextsep}{5pt plus 2pt minus 2pt}%
\begin{figure}[h]
\centering
\includegraphics[width=\textwidth]{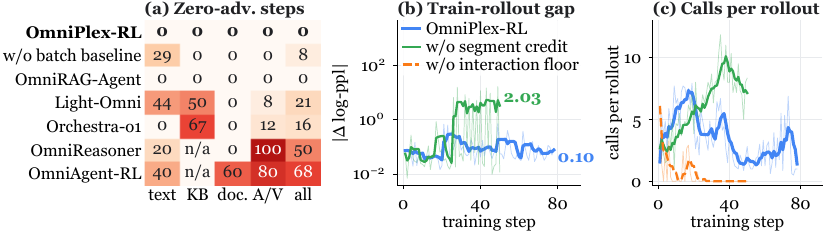}\par\nointerlineskip
\caption{Credit under one rollout: (a) all-zero-advantage steps (\%); (b) train-rollout gap; (c) calls.}
\label{fig:rq5}
\end{figure}\par}

\subsection{Robustness and Significance of the Gains (RQ6)}\label{sec:rq-robust}

\begin{figure}[t]
\centering
\includegraphics[width=\textwidth]{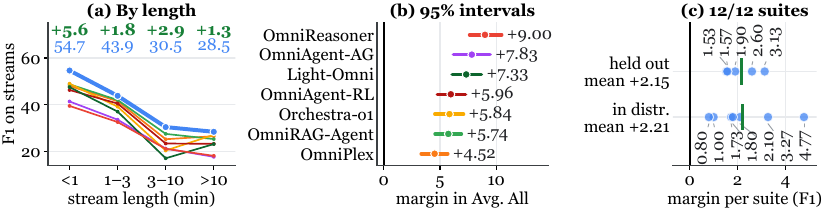}\par\nointerlineskip
\caption{Robustness: (a) F1 by stream length; (b) 95\% intervals of the margin; (c) margin per suite.}
\label{fig:rq6}
\end{figure}

As shown in Figure~\ref{fig:rq6}, following the length-split analysis of OmniAgent-RL~\citep{OmniAgent-RL},
OmniPlex-RL is \textbf{ahead at every stream length}, from $+5.6$ under a minute to $+1.3$ over ten minutes (a),
\textbf{significant against every baseline}, its $95\%$ paired-bootstrap interval excluding zero against all seven
(b), and \textbf{ahead on all twelve suites}, as much held out ($+2.15$) as in distribution ($+2.21$) (c).

\subsection{Accuracy against Interaction Cost (RQ7)}\label{sec:rq-cost}

\begin{wrapfigure}[9]{r}{0.45\textwidth}
\centering
\includegraphics[width=0.45\textwidth]{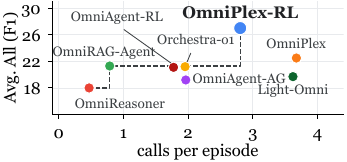}\par\nointerlineskip
\caption{Accuracy against calls per episode.}
\label{fig:rq7}
\end{wrapfigure}
As shown in Figure~\ref{fig:rq7}, following OmniAgent-AG~\citep{OmniAgent-AG}, we place each agent of
Table~\ref{tab:main} by calls per episode and Avg.~All F1; the dashed frontier joins those no cheaper agent beats:
OmniReasoner ($18.0$ at $0.47$ calls), OmniRAG-Agent ($21.3$ at $0.79$) and OmniPlex-RL. \textbf{More accuracy per
look:} OmniPlex-RL tops it at $27.0$ F1 with $2.8$ calls, while the untrained OmniPlex and Light-Omni reach
$22.5$ and $19.7$ using $3.7$ and $3.6$ calls.

\subsection{Analysis under Controlled Checks (RQ8)}\label{sec:rq-checks}

\begin{figure}[b]
\centering
\IfFileExists{figs/rq8_checks.pdf}{\includegraphics{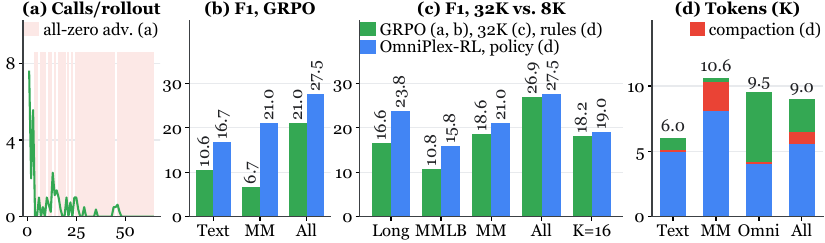}}%
{\fbox{\parbox[c][110pt][c]{0.97\textwidth}{\centering figs/rq8\_checks.pdf (exp/latex\_figs/plot\_rq8.py)}}}\par\nointerlineskip
\caption{Controlled checks: (a) GRPO calls; (b) F1 at one budget; (c) 32K vs.\ 8K; (d) tokens used.}
\label{fig:rq8}
\end{figure}

\begin{wraptable}[14]{l}{0.55\textwidth}
\centering\setlength{\abovecaptionskip}{0pt}
\caption{Answer-level metrics (Avg.~All, \%) of the Table~\ref{tab:main} runs; Acc: gold contained;
J: by GPT-4.1-mini.}
\label{tab:checks}
\vspace{2mm}
{\small\setlength{\tabcolsep}{2.2pt}
\begin{tabular*}{\linewidth}{@{\extracolsep{\fill}}l cccc cc@{}}
\toprule
\textbf{Method} & \textbf{F1} & \textbf{EM} & \textbf{Acc} & \textbf{F1\,$\ge$\,0.5} & $\mathbf{J}_{\mathrm{open}}$ & $\mathbf{J}_{\mathrm{all}}$ \\
\midrule
Qwen2.5-Omni-3B & 11.5 & 10.8 & 10.9 & 11.4 & 3.0 & 11.3 \\
OmniAgent-AG & 19.2 & 13.8 & 16.2 & 18.1 & 15.5 & 20.1 \\
OmniPlex & 22.5 & 17.2 & 19.2 & 21.5 & 15.5 & 22.9 \\
OmniRAG-Agent & 21.3 & 15.1 & 19.8 & 18.7 & 15.5 & 22.8 \\
Orchestra-o1 & 21.2 & 17.6 & 18.2 & 20.8 & 13.7 & 21.5 \\
OmniAgent-RL & 21.1 & 16.8 & 17.6 & 20.8 & 14.8 & 21.7 \\
Light-Omni & 19.7 & 15.9 & 17.1 & 18.8 & 11.8 & 19.6 \\
OmniReasoner & 18.0 & 12.9 & 15.7 & 16.6 & 14.2 & 18.9 \\
\midrule
\rowcolor{sOmni!8}\textbf{OmniPlex-RL} & \textbf{27.0} & \textbf{20.0} & \textbf{22.2} & \textbf{26.2} & \textbf{20.8} & \textbf{27.4} \\
\bottomrule
\end{tabular*}}
\end{wraptable}
\leavevmode\textbf{Answer-level metrics agree with F1:} OmniPlex-RL leads every column of
Table~\ref{tab:checks}, including the judge with letter accuracy on choice suites (all: $27.4$ vs.\ $22.9$); on
open-ended suites its judge accuracy ($20.8\%$) matches its token F1 ($20.2$). New runs decode greedily (full
system: $27.5$ Avg.~All, $27.8$ in a rerun; Appendix~\ref{app:exp-checks}). \textbf{A moving batch
baseline keeps the signal a group baseline loses:} GRPO in our loop, changing only the baseline ($2$ prompts
$\times$ $4$ rollouts per step vs.\ our $8\times1$), has all-zero advantages in $82.8\%$ of steps, its calls per
rollout fall from $1.52$ to $0.00$ (Fig.~\ref{fig:rq8}a), and at step $64$ it scores $21.0$ Avg.~All vs.\ $27.5$
(b). \textbf{A $4{\times}$ window does not replace compaction:} at $W{=}32$K with no folds, the
checkpoint scores $26.9$ Avg.~All vs.\ $27.5$ at $8$K with compaction (largest request $13.5$K vs.\ $7.7$K tokens);
the gap is widest on documents ($23.8$ vs.\ $16.6$ on LongDocURL, $15.8$ vs.\ $10.8$ on MMLB-Doc) and holds at
$K{=}16$ ($19.0$ vs.\ $18.2$), as a larger $W$ only raises $n_{\mathrm{fill}}$ (Proposition~1; Fig.~\ref{fig:rq8}c).
\textbf{Compaction is a small share of the cost:} $0.33$ of an episode's $4.07$ LLM requests, $858$ of
$9{,}028$ input tokens ($9.5\%$) and $0.66$ of $4.8$\,s LLM time; read-back adds only embedding requests, and a whole
episode ends in $6.4$\,s of wall-clock time (d).

\subsection{Case Study (RQ9)}\label{sec:case}

{\setlength{\intextsep}{8pt plus 2pt minus 2pt}%
\begin{table}[h]
\centering
\caption{Case study on Daily-Omni \#805 ($60$\,s clip): traces and three-run answers from the logs.}
\label{tab:case}
\vspace{2mm}
{\footnotesize
\parbox{\textwidth}{\textbf{Question.} Which visual element directly coincides with the audio discussion of unpaid
overtime exceeding 80 hours per month? (A) Employees working at desks in a busy office (\textbf{gold}); (B) A crowded public
transportation hub; (C) Salarymen walking on a platform in dark suits; (D) A blue screen displaying vacation day
statistics.}\par\vspace{2mm}
\includegraphics[width=\textwidth]{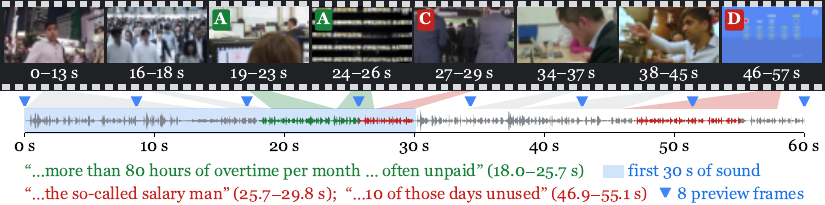}\par\vspace{2mm}
\setlength{\tabcolsep}{3pt}\renewcommand{\arraystretch}{1.25}
\begin{tabularx}{\textwidth}{@{}>{\raggedright\arraybackslash}p{2.45cm} >{\raggedright\arraybackslash}X c c@{}}
\toprule
\textbf{Method} & \textbf{Trace} & \textbf{Runs} & \textbf{F1} \\
\midrule
\mbox{Qwen2.5-Omni-3B} & The question text alone; no media, no tools. & C\,C\,C & 0.00 \\
\midrule
OmniAgent-AG &
\ctag{capA}{audio caption} ``00:17--00:24: Explanation of the unpaid overtime \dots'' $\rightarrow$
\ctag{capC}{watch 0-60 s} $\rightarrow$ \ctag{capM}{memory} ``C. \dots\ the visual element shows salarymen, which aligns with the context''
& C\,C\,C & 0.00 \\
OmniReasoner & Preview frame times as text; answers without a zoom. & D\,C\,A & 0.33 \\
OmniRAG-Agent & Answers without a tool call. & A\,D\,C & 0.33 \\
\midrule
OmniPlex & \multirow{4}{\linewidth}{The same opening view as OmniPlex-RL (the preview frames, the first 30\,s of sound, the
question); each answers at once, without a further look.} & A\,D\,D & 0.33 \\
Orchestra-o1 & & C\,D\,D & 0.00 \\
OmniAgent-RL & & D\,A\,D & 0.33 \\
Light-Omni & & A\,D\,D & 0.33 \\
\midrule
\rowcolor{sOmni!8}\textbf{OmniPlex-RL}\newline{\scriptsize\textbf{native replay}} &
\textbf{One native context}\,\raisebox{-0.3\height}{\includegraphics[height=2.7mm]{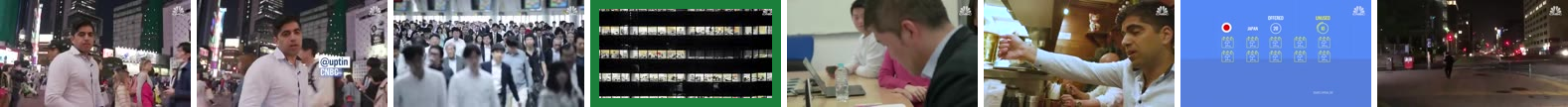}}\,$+$\,%
\raisebox{-0.3\height}{\includegraphics[height=2.7mm,width=10mm]{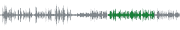}}\,$+$\,question
$\rightarrow$\,\textbf{(A)}: it holds the overtime speech (green) and the 25.7\,s office frame (outlined).
In run 2 the option votes (App.~\ref{app:protocol}) turn its (D) into (A). & \textbf{A\,A\,A} & \textbf{1.00} \\
\bottomrule
\end{tabularx}}
\end{table}}

As shown in Table~\ref{tab:case}, the answer lies in aligning sound with image: OmniPlex-RL is right in all three
runs, while no other column is right in more than one. \textbf{Text carriers match words, not moments:}
OmniAgent-AG's captions even date the overtime passage to 00:17--00:24, yet its memory picks the shot of the next
sentence, the ``salary man'' over men in dark suits on a platform (C), in all three runs, as does the bare backbone
from the question text alone.
\textbf{A native context keeps sound and frames together:} its opening view holds eight frames evenly spaced from $0$
to $60$\,s and the first $30$\,s of sound, so OmniPlex-RL holds both the overtime speech and the $25.7$\,s office
frame in one native context and ends on (A) in all three runs, the only column that does so (Appendix~\ref{app:exp-case},
Table~\ref{tab:exp-case}).

\section{Conclusion}\label{sec:conclusion}

We presented OmniPlex-RL, a native omni-modal agent that reads corpora, knowledge bases, long documents and
audio-video streams as they are. As native observations fill the window before the call budget is spent, it
compacts its context into segments linked by an omni-modal hypergraph memory whose units keep the call that
re-opens their raw media. As folding leaves RL no consistent sample, it trains each segment as its own sample
under single-rollout RL with a per-modality moving batch baseline. On twelve benchmarks, it leads every
suite, $4.5$ F1 above the strongest baseline, with gains that hold on the five held-out suites and at every stream
length. Its analyses trace the gains to their sources: beyond text the window binds before the call budget, the
read-back carries most of what survives a fold, and the moving batch baseline leaves no training step without a
signal. Controlled checks confirm them: it leads under answer-level metrics, keeps a
signal where a same-budget group baseline loses it, beats a $4{\times}$ window without compaction, and spends $9.5\%$ of
its input tokens on compaction, so its accuracy gains come at a small, measured cost in tokens and time.

\clearpage
\setlength{\textfloatsep}{20pt plus 2pt minus 4pt}\setlength{\abovecaptionskip}{10pt}\setlength{\intextsep}{12pt plus 2pt minus 2pt}%

\subsection*{Acknowledgments}
This work is supported by the National Research Foundation, Singapore, under its Frontier Competitive Research Programme (NRF-F-CRP-2024-0005). Any opinions, findings and conclusions or recommendations expressed in this material are those of the authors and do not reflect the views of National Research Foundation, Singapore.

\begingroup\setlength{\bibsep}{5.20pt}

\subsection*{AI use statement}

We used large language models (LLMs) only as assistants: to polish the language and to help with code, figures
and tables. The research questions, method, experiments, analyses and conclusions are our own; we checked all
AI-assisted text, code and results and take full responsibility for this paper.

\subsection*{Ethics statement}

This work uses twelve public benchmarks (Appendix~\ref{app:data}) under their licenses, with no new data, human subjects or personal data. A tool-using agent could target private media or answer without support. To limit both, every tool reads a fixed local corpus, index, document or stream, never the live web, and each memory unit keeps the call that re-opens its source, so the evidence can be traced.

\subsection*{Reproducibility statement}

Code and data (see Abstract) include scripts. Sections~\ref{sec:method} and~\ref{sec:setup} give the method and setup; the appendix gives prompts, proofs, algorithm, datasets, protocol, baselines and hyperparameters.

\bibliography{iclr2027_conference}
\bibliographystyle{iclr2027_conference}
\endgroup

\newpage
\appendix
\section*{Appendix} 

\newcommand{\pfont}{\fontencoding{T1}\fontfamily{phv}\fontsize{5.4}{6.35}\selectfont}
\definecolor{pFrame}{HTML}{1F2A44}
\definecolor{pBack}{HTML}{F5F7FC}
\definecolor{pSlotC}{HTML}{1D4ED8}
\definecolor{pAltC}{HTML}{9A3412}
\newcommand{\pslot}[1]{{\color{pSlotC}\{#1\}}}
\newcommand{\palt}[1]{{\color{pAltC}\,[#1]}}
\newcommand{\prole}[1]{{\bfseries #1:}\ }
\newcommand{\ptrig}[1]{{\itshape #1}\,$\rightarrow$\ }
\newcommand{\pboxsep}{1mm}
\newtcolorbox{pbox}[1][]{colback=pBack,colframe=pFrame,boxrule=0.5pt,arc=1mm,
  left=1mm,right=1mm,top=0.6mm,bottom=0.6mm,boxsep=0.4mm,toptitle=0.15mm,bottomtitle=0.15mm,
  fonttitle=\fontencoding{T1}\fontfamily{phv}\fontsize{5.9}{6.9}\selectfont\bfseries,
  fontupper=\pfont,before skip=0pt,after skip=0pt,#1}
\makeatletter
\newenvironment{pfigure}{\par\noindent\begin{minipage}[b]{\textwidth}\def\@captype{figure}}{\end{minipage}\par}
\makeatother
\section{Prompts Used in OmniPlex-RL}\label{app:prompt}
All prompts are the code's own strings, verbatim: a \pslot{slot} is filled at run time and a
\palt{bracket} names the questions a line is sent on. Each is answered by the policy $\pi_\theta$
itself, as no other language model is prompted ($\operatorname{Ext}$ is a local parser and $\phi$ a text
encoder), and those of Appendices~\ref{app:prompt-agent}--\ref{app:prompt-compact} serve training and
evaluation alike, so evaluation reuses the prompts of training without any change.

\subsection{Agentic Interaction Prompt}\label{app:prompt-agent}
Figure~\ref{fig:prompt-agent} gives $\mathbf{p}(x)$ of Eq.~(\ref{eq:loop}): one system frame, filled with
the tools of the question's environment kind, the user message, the policy's first look at a photograph,
and the turn protocol of \S\ref{sec:agent}. Every observation then enters the context natively, as rendered pages, a picture or
frames with sound, and is never captioned by another model on the way; the prompts only frame the question and the
calls.
\begin{pfigure}
\begin{minipage}[t]{0.495\textwidth}\vspace{0pt}
\begin{pbox}[title={System prompt (every environment)},colback=pBack]
You answer a question by looking things up in the environment you are given. You cannot see the environment until you ask.\par\vspace{1.2pt}
\pslot{tool blocks of the environment kind (coloured boxes)}\par\vspace{1.2pt}
-{}-{}-{}- BEGIN FUNCTION \#\pslot{n}: finish -{}-{}-{}-\newline
Description: Return the final result when you have a definitive answer or cannot progress further. Provide a concise answer plus a brief, evidence-grounded explanation.\newline
Parameters:\newline
\hspace*{0.66em}(1) answer (string, required): A succinct, final answer.\newline
\hspace*{0.66em}(2) explanation (string, required): A brief explanation for your final answer. For this section only, cite evidence documents inline by placing their docids in square brackets at the end of sentences (e.g., [20]). Do not include citations anywhere else.\newline
\hspace*{0.66em}(3) confidence (string, optional): Confidence: your confidence score between 0\% and 100\% for your answer\newline
-{}-{}-{}- END FUNCTION \#\pslot{n} -{}-{}-{}-\par\vspace{1.2pt}
For each call, emit a json object inside <{}tool\_{}call>{}<{}/tool\_{}call>{} tags:\newline
<{}tool\_{}call>{}\newline
\{\textquotedbl{}name\textquotedbl{}: <{}name>{}, \textquotedbl{}arguments\textquotedbl{}: <{}args>{}\}\newline
<{}/tool\_{}call>{}\newline
Submit with: <{}tool\_{}call>{}\newline
\{\textquotedbl{}name\textquotedbl{}: \textquotedbl{}finish\textquotedbl{}, \textquotedbl{}arguments\textquotedbl{}: \{\textquotedbl{}answer\textquotedbl{}: \textquotedbl{}...\textquotedbl{}\}\}\newline
<{}/tool\_{}call>{}\newline
You may make at most 8 tool calls, so make each one count; submit as soon as you can support an answer. Give the answer only, with no explanation; if the question lists options, answer with the letter.
\end{pbox}
\par\vspace{\pboxsep}
\begin{pbox}[title={User message},colback=pBack]
\pslot{the question\textquotesingle{}s photograph, or the stream\textquotesingle{}s preview: its frames and first 30 s of sound}\newline
Question: \pslot{question}\newline
Reply with the option letter only.\palt{choice questions}\newline
What the question\textquotesingle{}s own media show (your first look): \pslot{first-look note}\palt{a question with a photograph}
\end{pbox}
\par\vspace{\pboxsep}
\begin{pbox}[title={First-look prompt},colback=pBack]
\prole{System}You are looking at the material a question came with, before answering it. In at most four sentences, write what is shown or heard that could matter: the subject\textquotesingle{}s identity if you recognise it (a place, a building, a species, a product, a person\textquotesingle{}s role), any text on screen, names, numbers, objects, actions, what is said. Only what is actually shown; write \textquotesingle{}unsure\textquotesingle{} rather than guess.\par\vspace{1.2pt}\prole{User}\pslot{photograph}\newline
Question: \pslot{question}\newline
What do you see and hear here that could matter for this question?
\end{pbox}
\par\vspace{\pboxsep}
\begin{pbox}[title={Corpus \textperiodcentered\ BC-Plus, HotpotQA, MuSiQue},colback=bandTxt]
-{}-{}-{}- BEGIN FUNCTION \#1: search -{}-{}-{}-\newline
Description: Search the corpus and get back the top passages with their identifiers. Query with the fact you are missing rather than the whole question; a multi-hop question usually needs one search per hop, using what the previous hit told you. Each call consumes context.\newline
Parameters:\newline
\hspace*{0.66em}(1) query (string, required): What to look for.\newline
\hspace*{0.66em}(2) topk (integer, optional): How many results to return (default 5).\newline
-{}-{}-{}- END FUNCTION \#1 -{}-{}-{}-
\end{pbox}
\end{minipage}\hfill
\begin{minipage}[t]{0.495\textwidth}\vspace{0pt}
\begin{pbox}[title={Knowledge base \textperiodcentered\ E-VQA, InfoSeek},colback=bandKb]
-{}-{}-{}- BEGIN FUNCTION \#1: search\_{}by\_{}image -{}-{}-{}-\newline
Description: Look up the image attached to the question in the knowledge base, and get back the entries whose subject looks like it, each with its text and its own picture. Start here when the question points at something in the image (\textquotesingle{}this lake\textquotesingle{}, \textquotesingle{}this bird\textquotesingle{}) rather than naming it -{}- a text search cannot find an entity the question never names. Once an entry tells you the name, \`{}search\`{} can follow up on it.\newline
Parameters:\newline
\hspace*{0.66em}(1) topk (integer, optional): How many entries to return (default 5).\newline
-{}-{}-{}- END FUNCTION \#1 -{}-{}-{}-\par\vspace{1.2pt}
-{}-{}-{}- BEGIN FUNCTION \#2: search -{}-{}-{}-\newline
Description: Search the knowledge base for entries about an entity. Each hit comes back as the entry\textquotesingle{}s text together with its image, because the base is multimodal and the picture often carries what the text does not. Query with what you are trying to identify -{}- a species, a landmark, a model -{}- not with the question itself. Each call consumes context, so prefer a sharper query over a second call.\newline
Parameters:\newline
\hspace*{0.66em}(1) query (string, required): What to look for.\newline
\hspace*{0.66em}(2) topk (integer, optional): How many results to return (default 5).\newline
-{}-{}-{}- END FUNCTION \#2 -{}-{}-{}-
\end{pbox}
\par\vspace{\pboxsep}
\begin{pbox}[title={Document \textperiodcentered\ LongDocURL, MMLB-Doc},colback=bandDoc]
-{}-{}-{}- BEGIN FUNCTION \#1: search\_{}pages -{}-{}-{}-\newline
Description: Find which of this document\textquotesingle{}s \pslot{n} pages mention something. Returns page numbers with a text snippet, ranked. The snippet is extracted text only -{}- figures, charts and table layout are not in it, so follow a hit with read\_{}page to actually look at the page.\newline
Parameters:\newline
\hspace*{0.66em}(1) query (string, required): Words expected to appear on the page.\newline
\hspace*{0.66em}(2) topk (integer, optional): How many pages to return (default 5).\newline
-{}-{}-{}- END FUNCTION \#1 -{}-{}-{}-\par\vspace{1.2pt}
-{}-{}-{}- BEGIN FUNCTION \#2: read\_{}page -{}-{}-{}-\newline
Description: Look at pages of this document as images. It has \pslot{n} pages, numbered 1 to \pslot{n}. Pass the page numbers you want, at most 3 per call. Use this once you know roughly where to look -{}- the page image is the only way to read a chart, a table, or anything the layout carries.\newline
Parameters:\newline
\hspace*{0.66em}(1) pages (array, required): Page numbers to look at, between 1 and \pslot{n}.\newline
-{}-{}-{}- END FUNCTION \#2 -{}-{}-{}-
\end{pbox}
\par\vspace{\pboxsep}
\begin{pbox}[title={Stream \textperiodcentered\ OVBench, Daily-Omni, FineVideo, LVOBench, WorldSense},colback=bandOmni]
-{}-{}-{}- BEGIN FUNCTION \#1: watch -{}-{}-{}-\newline
Description: Re-watch a time range of the video at higher temporal and spatial detail, and re-hear its audio. The opening view of the video is a coarse preview: long videos are sampled to a handful of frames, so brief events fall between them. Call watch with the interval you need (seconds from the start) and the segment comes back as real frames and sound, not a description. Prefer short intervals -{}- a tight window returns finer detail than a wide one for the same budget, and each call consumes context.\newline
Parameters:\newline
\hspace*{0.66em}(1) start (number, required): Start of the interval, in seconds from the beginning of the video.\newline
\hspace*{0.66em}(2) end (number, required): End of the interval, in seconds. Keep the span under a few minutes.\newline
\hspace*{0.66em}(3) modality (string, optional): What to return: \textquotesingle{}both\textquotesingle{} (default), \textquotesingle{}video\textquotesingle{} for frames only, or \textquotesingle{}audio\textquotesingle{} for sound only.\newline
-{}-{}-{}- END FUNCTION \#1 -{}-{}-{}-
\end{pbox}
\end{minipage}
\par\vspace{\pboxsep}
\begin{pbox}[title={Turn protocol},colback=pBack]
\ptrig{a reply without a call, once}No tool call found. Emit one inside <{}tool\_{}call>{}<{}/tool\_{}call>{}, or submit with the \`{}finish\`{} tool.\par\vspace{1.2pt}\ptrig{after every observation}[\pslot{k} tool call(s) left]\par\vspace{1.2pt}\ptrig{a call already made, bar a media re-open in a later segment}You already called \pslot{tool} with these exact arguments and got the result above. Repeating it returns the same thing. Use different arguments, open one of the results, or finish.\par\vspace{1.2pt}\ptrig{an episode that ends without \texttt{finish}}[No tool calls left. Answer now with the \`{}finish\`{} tool, using what you have seen.]\hspace*{0.33em}Reply with the option letter only.\palt{choice questions}
\end{pbox}
\setlength{\abovecaptionskip}{7.15pt}%
\caption{\label{fig:prompt-agent}
Prompt $\mathbf{p}(x)$ for the policy $\pi_\theta$ in Eq.~(\ref{eq:loop}), with the first-look prompt and the turn protocol.}
\end{pfigure}
\newpage
\subsection{Compaction and Hand-over Prompts}\label{app:prompt-compact}
Three prompts serve a segment that closes (Eq.~(\ref{eq:close}); Figure~\ref{fig:prompt-compact}): the
hand-over $h_k$, in four fixed parts, which on a choice question also copies the options and asks for an
option letter; an evidence note for each media observation, whose reply after $\operatorname{keep}$ is
$z_t$ in Eq.~(\ref{eq:note}); and the successor prompt, holding $h_k$ and the read-back $\mathbf{b}_k$ of
Eq.~(\ref{eq:succ}), each evidence line of which ends in the call that re-opens it, so the successor can return to any raw observation
with one call, as Proposition~2 states.
\begin{pfigure}
\begin{minipage}[t]{0.495\textwidth}\vspace{0pt}
\begin{pbox}[title={Hand-over prompt (free-form answers)},colback=pBack]
Your context is full and will be cleared. Write a short hand-over for yourself, inside <{}summary>{}<{}/summary>{}, with exactly these four parts:\par\vspace{1.2pt}
1. Question: copy the question exactly as it was asked.\newline
2. Seen: what you actually observed that bears on the question, one line each, each with where it came from (a page number, a time range in seconds, an entry name or docid). Only what you saw; nothing guessed.\newline
3. Best answer so far: only if nothing is still missing (part 4 says \textquotedbl{}nothing\textquotedbl{}), a short answer (a name, a number, a phrase); otherwise write \textquotedbl{}undecided\textquotedbl{}.\newline
4. Still missing: what one more look would have to show, if anything.\par\vspace{1.2pt}
Shape:\newline
<{}summary>{}\newline
Question: ...\newline
Seen: - ... (where)\newline
\hspace*{1.98em}- ... (where)\newline
Best answer so far: a short answer, or undecided\newline
Still missing: ..., or nothing\newline
<{}/summary>{}\par\vspace{1.2pt}
Be brief and literal. Put nothing outside the tags.
\end{pbox}
\par\vspace{\pboxsep}
\begin{pbox}[title={Evidence-note prompt},colback=pBack]
\prole{System}You are recording evidence for a question. Look at what a tool returned and write, in at most three sentences, what in it bears on the question: quote the exact words, numbers, names, captions or timestamps you see. If nothing bears on it, write \textquotesingle{}nothing relevant\textquotesingle{}. Do not answer the question and do not name an option or a letter: record what is shown, nothing more; do not guess.\par\vspace{1.2pt}\prole{User}\pslot{for a knowledge-base result, the question\textquotesingle{}s photograph} \pslot{the observation\textquotesingle{}s images, or its frames and sound}\newline
The first image is the question\textquotesingle{}s own photograph; the rest are what the tool returned.\palt{knowledge-base results}\newline
Question: \pslot{question stem, without options}\newline
Tool result (\pslot{the call that produced it}): \pslot{“the images above”, “the frames and sound above”, or the first entry’s text, up to 500 characters}\newline
What here bears on the question?
\end{pbox}
\end{minipage}\hfill
\begin{minipage}[t]{0.495\textwidth}\vspace{0pt}
\begin{pbox}[title={Successor prompt},colback=pBack]
You are continuing this task in a fresh context. A previous session of yours made the progress below; read it, then act.\par\vspace{1.2pt}
<{}previous\_{}progress>{}\newline
\pslot{hand-over}\newline
<{}/previous\_{}progress>{}\par\vspace{1.2pt}
<{}memory>{}\newline
\pslot{read-back}\newline
<{}/memory>{}\par\vspace{1.2pt}
Do not write another summary. Your reply must be exactly one tool call inside <{}tool\_{}call>{}<{}/tool\_{}call>{} -{}- a tool from the list to look further, or \`{}finish\`{} with the answer.\newline
[\pslot{k} tool call(s) left. Use them if the summary is not enough to answer; otherwise submit with \`{}finish\`{}.]
\end{pbox}
\par\vspace{\pboxsep}
\begin{pbox}[title={Read-back of MMLB-Doc question 502, as the successor received it},colback=pBack]
<{}prior\_{}findings>{}\newline
[Evidence]\newline
- The image shows that Cubans and South Americans in the U.S. are more likely than some other Hispanic origin groups to say they have a positive impression of capitalism. Additionally, Cubans and South Americans are more likely to express dissatisfaction with the nation\textquotesingle{}s direction. (from read\_{}page(pages=[95, 103, 104]))\newline
- The text states that Cubans, more than other Hispanic origin groups, are more likely than others to say that the Republican Party represents people like them somewhat or very well. (from read\_{}page(pages=[4, 29]))\newline
[Re-open (re-issue any of these calls to see the original evidence)]\newline
\hspace*{0.66em}- read\_{}page(pages=[95, 103, 104])\newline
\hspace*{0.66em}- read\_{}page(pages=[4, 29])\newline
<{}/prior\_{}findings>{}
\end{pbox}
\end{minipage}
\setlength{\abovecaptionskip}{7.15pt}%
\caption{\label{fig:prompt-compact}
Prompts for compaction in Eqs.~(\ref{eq:note}) and~(\ref{eq:succ}), with the read-back $\mathbf{b}_1$ of the case study.}
\end{pfigure}
\subsection{Evaluation-time Prompts}\label{app:prompt-eval}
Figure~\ref{fig:prompt-eval} gives the prompts of the evaluation-time rules of Appendix~\ref{app:protocol}: the look-up,
the grounded finish, the short answer, the reading note, the choice re-ask and the photograph answer of E-VQA.

Like the prompts above, each is answered by the policy $\pi_\theta$ itself, and none calls an external model.
\begin{pfigure}
\begin{minipage}[t]{0.495\textwidth}\vspace{0pt}
\begin{pbox}[title={Look-up before the first turn},colback=pBack]
\ptrig{knowledge base}Before your first call, the knowledge base was searched by the question\textquotesingle{}s own photograph; the best-matching entries are below (this counted as one call). Identify the subject from them, look further if none of them is it, then submit with \`{}finish\`{}.\par\vspace{1.2pt}\ptrig{corpus}Before your first call, the corpus was searched with the question itself; the passages are below (this counted as one call). Search once more for the fact they do not settle, then submit with \`{}finish\`{}.
\end{pbox}
\par\vspace{\pboxsep}
\begin{pbox}[title={Grounded finish},colback=pBack]
\ptrig{document, pages surfaced}Not submitted: the answer must rest on a page this episode has looked at. The pages your search ranked highest are opened below (read\_{}page \pslot{pages}); read them, then submit with \`{}finish\`{}, or look further.\par\vspace{1.2pt}\ptrig{document, none surfaced}Not submitted: nothing in this episode has looked at the document. Its pages were searched with the question below; open the likely ones with \`{}read\_{}page\`{}, then finish.\par\vspace{1.2pt}\ptrig{corpus}Not submitted: one search rarely settles this kind of question. To check your proposed answer \textquotesingle{}\pslot{answer}\textquotesingle{}, the corpus was searched for it; the passages are below. Confirm it, revise it, or search once more for the fact still missing, then finish.\par\vspace{1.2pt}\ptrig{no look to take}Not submitted: nothing in this episode has looked at the evidence yet. Use \pslot{tool} first, then submit with \`{}finish\`{}.\newline
[\pslot{k} tool call(s) left]\par\vspace{1.2pt}Not submitted: one look is rarely enough for this question. Use \pslot{tool} once more for the fact your answer still relies on, then submit with \`{}finish\`{}.\newline
[\pslot{k} tool call(s) left]
\end{pbox}
\par\vspace{\pboxsep}
\begin{pbox}[title={Short answer (knowledge base)},colback=pBack]
\ptrig{appended to the question and the final request}Answer with a word or a short phrase, not a sentence; if the question offers alternatives, answer with one of them verbatim.
\end{pbox}
\end{minipage}\hfill
\begin{minipage}[t]{0.495\textwidth}\vspace{0pt}
\begin{pbox}[title={Reading note (corpus, except BC-Plus)},colback=pBack]
\prole{System}You are reading search results for a question. In at most two sentences, say what in them bears on the question -{}- quote the exact names, dates or numbers -{}- or say that nothing does. Do not answer the question; do not choose. Then, in one more sentence starting with \textquotesingle{}Still to look up:\textquotesingle{}, name the single fact or entity that must still be searched for before the question can be answered, or write \textquotesingle{}Still to look up: nothing\textquotesingle{}.\par\vspace{1.2pt}\prole{User}Question: \pslot{question}\par\vspace{1.2pt}
Results:\newline
\pslot{the passages, first 2,500 characters}\par\vspace{1.2pt}\ptrig{appended to the observation}[What bears on the question: \pslot{note}]
\end{pbox}
\par\vspace{\pboxsep}
\begin{pbox}[title={Choice re-ask (WorldSense, Daily-Omni, OVBench)},colback=pBack]
\prole{System}You answer a multiple-choice question about the material shown and heard. Reply with the option letter only.\par\vspace{1.2pt}\prole{User}\pslot{the question\textquotesingle{}s video and pictures, and a stretch of its sound}\newline
Question: \pslot{question stem}\newline
\pslot{the options, one line each as “A. …”, reversed or rotated}\newline
Reply with the option letter only.
\end{pbox}
\par\vspace{\pboxsep}
\begin{pbox}[title={Direct answer (E-VQA)},colback=pBack]
\prole{System}You answer a question about a photograph from what you can see and what you know. Answer with a word or a short phrase, not a sentence.\par\vspace{1.2pt}\prole{User}\pslot{the photograph}\newline
A knowledge-base entry that may be the photograph\textquotesingle{}s subject (it may also be wrong):\newline
[\pslot{title}] \pslot{entry text, first 600 characters}\par\vspace{1.2pt}
Question: \pslot{question}
\end{pbox}
\end{minipage}
\setlength{\abovecaptionskip}{7.15pt}%
\caption{\label{fig:prompt-eval}
Prompts of the evaluation-time rules of Appendix~\ref{app:protocol}, one box for each of the six rules.}
\end{pfigure}

\clearpage

\section{Theoretical Proof}\label{app:proofs}
This appendix proves the three propositions of \S\ref{sec:method}; notation follows that section.

\subsection{Proof of Proposition 1}\label{app:proof1}
\textbf{Proposition 1.} \textit{A context holds at most $n_{\mathrm{fill}}(x)$ full-size native looks, so if $n_{\mathrm{fill}}(x)<K$, an agent that keeps looking at full size must stop or compact it with at least $K-n_{\mathrm{fill}}(x)$ calls still unspent.}
\begin{rproof}
Fix $\mathcal{E}$ and $x$, and consider one context, opened with $\mathbf{p}(x)$ and grown by Eq.~(\ref{eq:loop}). It
holds at most one audio track, which a \texttt{watch} replaces, and everything else in it is appended and never
removed, so we split the length of Eq.~(\ref{eq:cost}) as
\begin{equation}
\ell(\mathbf{s})=\ell^{\circ}(\mathbf{s})+\tau\big(A(\mathbf{s})\big),\qquad
\ell^{\circ}(\mathbf{s}\oplus g\oplus o)=\ell^{\circ}(\mathbf{s})+\ell^{\circ}(g)+\ell^{\circ}(o)\ \ge\ \ell^{\circ}(\mathbf{s}),
\end{equation}
where $A(\mathbf{s})$ is the audio track, empty except on an audio-video stream, and $\ell^{\circ}$ counts everything
else, so $\ell^{\circ}$ is additive over $\oplus$ and non-decreasing. Write
$\Delta\ell^{\circ}_t=\ell^{\circ}(\mathbf{s}_{t+1})-\ell^{\circ}(\mathbf{s}_t)\ge0$. Without audio, $\ell=\ell^{\circ}$ and
$\Delta\ell^{\circ}_t=c(a_t)$. On a stream, whose only tool is \texttt{watch}, a \texttt{watch} adds its frames and also
swaps the audio track, removing the previous clip and inserting its own, so its cost $c(a_t)$ mixes what it adds with what it removes; there we take $\underline{c}_{\mathcal{E}}$ to be the least
$\Delta\ell^{\circ}_t$ of a full-size \texttt{watch}, i.e.\ the tokens it adds besides its audio clip, and account for the audio separately through
$\tau(A(\mathbf{s}))\le30\times25=750$, as every track, the preview's included, lasts at most $30$\,s at $25$ tokens per second
(\S\ref{sec:agent}), with equality right after a full-size \texttt{watch}, whose audio clip is the full $30$\,s.

Let $t_1<\dots<t_n$ be the turns of the full-size looks made in the context. Then
\begin{equation}
\begin{aligned}
\ell(\mathbf{s}_{t_n+1})\ &\overset{\text{(a)}}{=}\ \ell^{\circ}\big(\mathbf{p}(x)\big)+\sum\nolimits_{t=1}^{t_n}\Delta\ell^{\circ}_t+\tau\big(A(\mathbf{s}_{t_n+1})\big)\\
&\overset{\text{(b)}}{\ge}\ \ell^{\circ}\big(\mathbf{p}(x)\big)+\sum\nolimits_{j=1}^{n}\Delta\ell^{\circ}_{t_j}+\tau\big(A(\mathbf{s}_{t_n+1})\big)\\
&\overset{\text{(c)}}{\ge}\ \ell^{\circ}\big(\mathbf{p}(x)\big)+\sum\nolimits_{j=1}^{n}\Delta\ell^{\circ}_{t_j}+\tau\big(A(\mathbf{p}(x))\big)
\ \overset{\text{(d)}}{\ge}\ \ell\big(\mathbf{p}(x)\big)+n\,\underline{c}_{\mathcal{E}},
\end{aligned}
\end{equation}
where (a) splits $\ell$ and telescopes $\ell^{\circ}$ from $\mathbf{s}_1=\mathbf{p}(x)$; (b) drops the turns that are not
looks, as every $\Delta\ell^{\circ}_t\ge0$; (c) holds as on a stream the $n$-th look is a full-size \texttt{watch}, so
$\tau(A(\mathbf{s}_{t_n+1}))=750\ge\tau(A(\mathbf{p}(x)))$, and without audio both sides are zero; and (d) uses
$\Delta\ell^{\circ}_{t_j}\ge\underline{c}_{\mathcal{E}}$ for every full-size look and
$\ell^{\circ}(\mathbf{p}(x))+\tau(A(\mathbf{p}(x)))=\ell(\mathbf{p}(x))$. As the model reads at most $W$ tokens,
$\ell(\mathbf{s}_{t_n+1})\le W$, so
\begin{equation}
n\ \le\ \frac{W-\ell\big(\mathbf{p}(x)\big)}{\underline{c}_{\mathcal{E}}}
\quad\Longrightarrow\quad n\ \le\ n_{\mathrm{fill}}(x),
\end{equation}
as $n$ is an integer: a context holds at most $n_{\mathrm{fill}}(x)$ full-size looks. If $n_{\mathrm{fill}}(x)<K$, an
agent that keeps looking at full size has by then made at most $n_{\mathrm{fill}}(x)$ calls when the next full-size look
no longer fits, and must stop or compact with at least $K-n_{\mathrm{fill}}(x)\ge1$ of its $K$ calls unspent, which is the
statement. The bound holds in every later context too, as a successor opens with
$\mathbf{p}(x)\oplus h_k\oplus\mathbf{b}_k$ (Eq.~(\ref{eq:succ})), of length at least $\ell(\mathbf{p}(x))$, so it too holds at most $n_{\mathrm{fill}}(x)$ full-size looks; an episode
that spends all its $K$ calls on full-size native looks thus spans $S\ge\lceil K/n_{\mathrm{fill}}(x)\rceil$ contexts in total.
\end{rproof}
\textbf{Instantiation.} The proposition holds for any costs and prompts; the measured costs decide when
$n_{\mathrm{fill}}(x)<K$. On the observations behind Table~\ref{tab:cost}, the least full-size cost of each kind against
its shortest prompt gives $\underline{c}_{\mathcal{E}}=1{,}786$ tokens for a knowledge-base search, $1{,}470$ for a
three-page read and $1{,}219$ for a $180$\,s watch (its $1{,}969$ tokens less the $750$-token clip that replaces the
preview's), against prompts of $928$, $401$ and $2{,}266$ tokens, hence $n_{\mathrm{fill}}=4$, $5$ and $4$, all below
$K=8$: one context spends at most $5/8$ of the budget, at least three calls stay unspent, and $S\ge2$. A text
search ($700$ tokens, prompt $388$) gives $n_{\mathrm{fill}}=11\ge K$, so the condition fails for text and a text-only agent can spend its whole budget
in one context. Beyond text, therefore, the window, not the budget, limits the full-size looks of a context, and compaction
lets an agent spend the rest of its budget.

\subsection{Proof of Proposition 2}\label{app:proof2}
\textbf{Proposition 2.} \textit{While a call remains, re-issuing the full address of a media observation $o$ restores $o$ exactly, giving at least $I(Y;o\mid h_k)$ more mutual information with the answer $Y$ than $h_k$ alone.}
\begin{rproof}
Let $Y$ be the answer, a discrete random variable jointly distributed with the episode, and let segment $k$ close
with context $\mathbf{s}$. A summary-only compaction hands the successor $h_k=\chi(\mathbf{s})$ for some, possibly
stochastic, map $\chi$, so $Y\to\mathbf{s}\to h_k$ is a Markov chain, $I(Y;\mathbf{s},h_k)=I(Y;\mathbf{s})$, and the chain
rule gives the data-processing inequality
\begin{equation}
I(Y;\mathbf{s})-I(Y;h_k)\ =\ I(Y;\mathbf{s}\mid h_k)\ \ge\ 0,
\end{equation}
whose gap $I(Y;\mathbf{s}\mid h_k)$ is exactly what the summary dropped about the answer. Now let $o=\mathcal{E}(a)$ be a
media observation of $\mathbf{s}$ whose unit $f$ is rendered in $\mathbf{b}_k$, so that $\operatorname{addr}(f)=a$ is in
the successor's context. The address records the call's arguments (every \texttt{watch} and \texttt{read\_page} in
full, a search query up to $120$ characters), and is \emph{full} when it records them completely. For a full address,
the environment is deterministic and serves an identical media call again, so
$\mathcal{E}(\operatorname{addr}(f))=\mathcal{E}(a)=o$: while a call remains ($N_t<K$), re-issuing the address appends
$o$ itself, not a description of it. The successor then holds $(h_k,\mathbf{b}_k,o)$, and by the chain rule and the
non-negativity of mutual information,
\begin{equation}
I(Y;h_k,\mathbf{b}_k,o)\ \ge\ I(Y;h_k,o)\ =\ I(Y;h_k)+I(Y;o\mid h_k)\ \ge\ \max\big\{I(Y;h_k),\,I(Y;o)\big\},
\end{equation}
so $I(Y;h_k,\mathbf{b}_k,o)-I(Y;h_k)\ge I(Y;o\mid h_k)$, which is the statement. The gain is strict exactly when
$I(Y;o\mid h_k)>0$, i.e.\ when the summary lost something about $Y$ that $o$ shows, and it holds for any $\chi$:
whatever the hand-over keeps, the successor knows at least what the raw observation tells. It thus also lowers the
error floor of any answer, since this floor falls as its context holds more information about $Y$: by Fano's
inequality, an answer $\hat y$ computed from a context $\mathbf{c}$ errs with probability
\begin{equation}
P_e(\mathbf{c})\ \ge\ \frac{H(Y\mid\mathbf{c})-1}{\log|\mathcal{Y}|}\ =\ \frac{H(Y)-I(Y;\mathbf{c})-1}{\log|\mathcal{Y}|},
\end{equation}
with $\mathcal{Y}$ the answer's range, so re-opening $o$ lowers the error floor of a summary-only successor by
$I(Y;o\mid h_k)/\log|\mathcal{Y}|$. Text units need no re-issue, as the memory stores their passages verbatim.
\end{rproof}

\subsection{Proof of Proposition 3}\label{app:proof3}
\textbf{Proposition 3.} \textit{With one rollout per prompt, a group baseline zeroes all advantages, while past the first batch of kind $d$ the moving batch baseline does so only if every reward equals the prior $\mu_d$.}
\begin{rproof}
At $\theta=\theta_{\mathrm{old}}$ every ratio is $\rho_i=1$, so neither clip in Eq.~(\ref{eq:obj}) is active (for
$\hat A_u<0$, $\zeta\hat A_u<\hat A_u$), and the policy-gradient part of the update,
\begin{equation}
\nabla_\theta\mathcal{J}\big|_{\theta_{\mathrm{old}}}=\frac{1}{n_{\mathcal{B}}}\sum_{(u,k)\in\mathcal{B}}\hat A_u\sum_{i\in\mathcal{I}_{u,k}}\nabla_\theta\log\pi_\theta\big(w^{u,k}_i\mid\mathbf{w}^{u,k}_{<i}\big)\ -\ \beta\,\nabla_\theta\mathrm{KL},
\end{equation}
carries a learning signal only through non-zero advantages. A group baseline normalises each rollout against the
rollouts $G(u)$ of its prompt,
\begin{equation}
\hat A^{\mathrm{G}}_u=\frac{R(u)-\operatorname*{mean}_{u'\in G(u)}R(u')}{\operatorname*{std}_{u'\in G(u)}R(u')+\delta}\ =\ 0
\qquad\text{whenever }|G(u)|=1,
\end{equation}
as the group mean is then $R(u)$ itself; every advantage thus vanishes at every
step, and falling back to the raw reward $R(u)$ leaves no baseline at all. Under Eq.~(\ref{eq:adv}), the baseline
of kind $d$ after its $m$-th batch is $\mu_d=\gamma^{m-1}\bar R_1+(1-\gamma)\sum_{j=2}^{m}\gamma^{m-j}\bar R_j$, with
$\bar R_j$ the mean reward of that kind's $j$-th batch: a convex combination, as the weights sum to one, of batches
drawn from the same environment. Take a batch of kind $d$ after its first, with running mean $\mu^-_d$ before it,
the prior $\mu_d$ of the statement. If its rewards differ, $\hat A_u$ is, before clipping, a strictly increasing affine
function of $R(u)$, so rollouts with different rewards get different values; the clip at $\pm\bar A$ is monotone, so it keeps
their order, and maps non-zero values to non-zero ones, so the advantages are not all zero, and rollouts are ranked and pushed apart.
If every rollout scores alike, $R(u)=r$, then $\bar R=r$, $V=0$ and $R(u)-\mu_d=r-(\gamma\mu^-_d+(1-\gamma)r)=\gamma(r-\mu^-_d)$,
so $\hat A_u\neq0$ whenever the batch departs from the running mean of its kind, and it points toward that history:
a uniformly failing batch is pushed down and a uniformly successful one up, while without the moving average
($\gamma=0$) the same batch would again give $\hat A_u=0$. Keying $(\mu_d,\sigma^2_d)$ by kind makes $\mu^-_d$ the history of batches drawn
from the same environment, so the sign of $r-\mu^-_d$ compares like with like. Hence one rollout per prompt zeroes every
group-baseline advantage, while a batch after the first of its kind gets all-zero advantages only if its rewards
are uniform and equal to the running mean $\mu^-_d$ before it, which is the statement.
\end{rproof}
\textbf{Instantiation.} In training (\S\ref{sec:rq-credit}), no optimizer step of OmniPlex-RL has all-zero advantages,
while the group baselines of four trained baselines zero out $15.8$--$68.4\%$ of their steps (Table~\ref{tab:exp-credit}).

\clearpage

\section{OmniPlex-RL Algorithm Details}\label{app:algo}
We present the full workflow of OmniPlex-RL in Algorithm~\ref{alg:omniplex} (notation of \S\ref{sec:method}), in three phases:
\textbf{(1) Native Interaction.} Given question $x$, the policy $\pi_\theta$ issues one call per turn to the environment
$\mathcal{E}$ and reads each observation natively, as frames, pages, pictures and sound, within a window $W$ and
budgets $T_{\max}$, $K$ (Eq.~(\ref{eq:loop})).
\textbf{(2) Compaction into Hypergraph Memory.} When a segment's context fills or its calls reach $C$ (Eq.~(\ref{eq:close})),
the policy re-reads each media observation into a note, every observation becomes an addressed hyperedge of $\mathcal{G}_k$,
and the successor opens from the prompt, the hand-over and the read-back $\mathbf{b}_k$ (Eqs.~(\ref{eq:note})--(\ref{eq:succ})).
\textbf{(3) Single-rollout RL.} Each prompt of a single-kind batch yields one rollout; its terminal reward is compared with the
moving baseline of the kind, and every segment is trained on its own context under the dual-clip objective
(Eqs.~(\ref{eq:reward})--(\ref{eq:obj})).

\begin{algorithm}[h!t]
\small
\caption{OmniPlex-RL: Native Agent, Hypergraph Compaction and Single-rollout RL}
\label{alg:omniplex}
\begin{algorithmic}[1]
\Require Question $x$, environment $\mathcal{E}$ with tools $\mathcal{T}$, policy $\pi_\theta$, window $W$, budgets $T_{\max},K,C$, threshold $\eta$
\Ensure Answer $\hat y$ (inference); updated parameters $\theta$ (training)

\vspace{1mm}
\State \textbf{// 1: Native Interaction within a Segment}
\State Initialize $\mathbf{s}_1\gets\mathbf{p}(x)$, $k\gets1$, $t_1\gets1$, $N\gets0$, $N_{\mathrm{rep}}\gets0$
\For{$t=1$ to $T_{\max}$}
    \State Generate response and call: $g_t\sim\pi_\theta(\cdot\mid\mathbf{s}_t)$, \ $a_t\gets\operatorname{call}(g_t)$
    \If{$a_t=\texttt{finish}$}
        \State \Return $\hat y\gets$ the answer submitted by $a_t$
    \ElsIf{$a_t\notin\mathcal{T}$}
        \State Refuse without charge: $o_t\gets$ a notice
    \ElsIf{$a_t$ repeats an earlier call and is not a media re-open after a hand-over}
        \State Refuse and charge: $o_t\gets$ a notice, \ $N\gets N+1$, \ $N_{\mathrm{rep}}\gets N_{\mathrm{rep}}+1$
    \Else
        \State Observe natively: $o_t\gets\mathcal{E}(a_t)$, \ $N\gets N+1$ \Comment{$N_t$ in Eq.~(\ref{eq:close})}
    \EndIf
    \State Append: $\mathbf{s}_{t+1}\gets\mathbf{s}_t\oplus g_t\oplus o_t$ \Comment{cost $c(a_t)=\ell(\mathbf{s}_{t+1})-\ell(\mathbf{s}_t)$}

    \vspace{1mm}
    \State \textbf{// 2: Compaction into Hypergraph Memory}
    \If{segment $k$ closes by Eq.~(\ref{eq:close})}
        \For{each $t'\in\mathcal{O}_k$ (at most six)}
            \State Look again and note: $\tilde z_{t'}\sim\pi_\theta(\cdot\mid o_{t'},\bar x)$, \ $z_{t'}\gets\operatorname{keep}(\tilde z_{t'})$
        \EndFor
        \State Add hyperedges $f_{t'}\gets\operatorname{Ext}(z_{t'})\cup\mathcal{M}_{t'}$, $\operatorname{addr}(f_{t'})\gets a_{t'}$ to $\mathcal{F}_k$ for all observations of segment $k$
        \State Hand over: $h_k\sim\pi_\theta(\cdot\mid\mathbf{s}_{t+1})$, sanitized by the loop; \ $\mathbf{q}_k\gets\phi(x\oplus h_k)$
        \State Read back: $\mathbf{b}_k\gets$ the $\kappa_b$ best units of $\mathcal{G}_1,\dots,\mathcal{G}_k$ under $\operatorname{sc}$, with addresses
        \State Open segment $k{+}1$: $\mathbf{s}_{t+1}\gets\mathbf{p}(x)\oplus h_k\oplus\mathbf{b}_k$, \ $t_{k+1}\gets t+1$, \ $k\gets k+1$
    \EndIf
\EndFor
\State Ask once for the answer and \Return $\hat y$ \Comment{the episode ended without \texttt{finish}}

\vspace{1mm}
\State \textbf{// 3: Single-rollout RL over Compacted Segments}
\For{each training step}
    \State Draw a batch $\mathcal{B}_x$ of prompts of one kind $d$; roll out \emph{once} per prompt by phases 1--2
    \State Reward each rollout $u$: $R(u)=\mathbf{1}[N_{\mathcal{T}}(u)>0]\,\big(\mathrm{F1}(\hat y_u,\mathcal{Y}^\star_u)-\min(\lambda N_{\mathrm{rep}}(u),\bar\lambda)\big)$
    \State Update kind statistics: $\mu_d\gets\gamma\mu_d+(1-\gamma)\bar R$, \ $\sigma^2_d\gets\gamma\sigma^2_d+(1-\gamma)V$
    \State Advantage: $\hat A_u=\operatorname{clip}\big((R(u)-\mu_d)/(\sigma_d+\delta),-\bar A,\bar A\big)$ on $\mathcal{I}_{u,k}$ of every segment $\mathbf{w}^{u,k}$ of $u$
    \State Update policy: ascend $\mathcal{J}(\theta)$ of Eq.~(\ref{eq:obj}) over mini-batches $\mathcal{B}$ of segments, where
    \State \hspace{\algorithmicindent}$\psi_i=\max\big(\min(\rho_i\hat A_u,\operatorname{clip}(\rho_i,1{-}\epsilon,1{+}\epsilon)\hat A_u),\,\zeta\min(\hat A_u,0)\big)$, \ $\rho_i=\frac{\pi_\theta(w_i\mid\mathbf{w}^{u,k}_{<i})}{\pi_{\theta_{\mathrm{old}}}(w_i\mid\mathbf{w}^{u,k}_{<i})}$
\EndFor
\end{algorithmic}
\end{algorithm}

\textit{Complexity Analysis.}
First, every context is bounded by the window, $\ell(\mathbf{s}_t)\le W$, so a turn costs at most one forward pass over
$W$ tokens and an episode $O(T_{\max}W)$, however much media it inspects;
with $S_u\le T_{\max}$ segments per rollout, context never grows with the length of an episode.

Second, compaction issues at most six note calls per segment, each over one observation and $\bar x$; the extractor is local,
and read-back scores the entities and hyperedges of each earlier graph with $d_\phi$-dimensional vectors,
$O(\sum_{j\le k}(|\mathcal{V}_j|+|\mathcal{F}_j|)\,d_\phi)$ per hand-over.
Third, one rollout per prompt instead of a group of $G$ cuts rollout cost by a factor of $G$,
and a step trains $\sum_{u}\sum_{k}|\mathbf{w}^{u,k}|\le|\mathcal{B}_x|\,T_{\max}W$ tokens; rollouts of a batch run in parallel,
and each segment enters the update as a sample of its own.

\clearpage

\setlength{\belowcaptionskip}{2mm}
\setlength{\intextsep}{6pt}
\setlength{\textfloatsep}{6pt}
\renewcommand{\arraystretch}{0.8}
\setlength{\extrarowheight}{3.5pt}
\setlength{\aboverulesep}{2.25pt}
\setlength{\belowrulesep}{2.25pt}
\renewcommand{\tabularxcolumn}[1]{m{#1}}
\makeatletter\renewcommand{\multirowsetup}{\setbox\strutbox\copy\@arstrutbox}\makeatother
\expandafter\let\expandafter\gYesChip\csname gYes\space\endcsname
\expandafter\let\expandafter\gNoChip\csname gNo\space\endcsname
\DeclareRobustCommand{\gYes}{\ifhmode\ifdim\lastskip>0pt\unskip~\fi\fi\gYesChip}
\DeclareRobustCommand{\gNo}{\ifhmode\ifdim\lastskip>0pt\unskip~\fi\fi\gNoChip}

\section{Benchmark Detail}\label{app:bench}
We propose no new benchmark: the twelve suites are public and keep their own questions and answers.
Throughout, $x$ is a question,
$\mathcal{Y}^\star$ its gold answers (with aliases) and $\hat y$ the submitted answer.

\subsection{Dataset Details}\label{app:data}
Table~\ref{tab:bench} lists the suites: 128 evaluation items each and 2{,}400 training prompts from the seven
in-distribution suites. \textbf{Text} suites query a corpus with \texttt{search};
\textbf{knowledge-base} suites query a CLIP ViT-L/14 index
whose entries each return an article \emph{and} its picture; the question's own photograph is part of
$\mathbf{p}(x)$ and is never retrieved. \textbf{Document} suites expose \texttt{search\_pages}, which ranks pages by
BM25 and returns page numbers only, and \texttt{read\_page}, which returns rendered pages; \textbf{omni} suites expose \texttt{watch}.
Splits are drawn by document (LongDocURL) or whole video (omni suites), so none is shared between training and
evaluation; MMLB-Doc keeps its answerable questions whose gold pages exist. Each E-VQA question shows an iNaturalist photograph of its taxon.

\begin{table}[h]
\centering
\caption{The twelve suites. \emph{Environment}: corpus, knowledge base, or the distinct documents or streams of
the evaluation items with their median length. $\dagger$: held out of training, as in Table~\ref{tab:main}.}
\label{tab:bench}
\small\setlength{\tabcolsep}{4pt}
\begin{tabular*}{\linewidth}{@{\extracolsep{\fill}}l l r r l l@{}}
\toprule
\textbf{Group} & \textbf{Suite} & \textbf{Train} & \textbf{Eval} & \textbf{Environment} & \textbf{Answer} \\
\midrule
\multirow{3}{*}{Text} & BC-Plus & 225 & 128 & corpus of 100{,}195 web documents & span \\
 & HotpotQA & 225 & 128 & Wikipedia-2018 passage corpus & span \\
 & MuSiQue$^\dagger$ & 0 & 128 & Wikipedia-2018 passage corpus & span \\
\midrule
\multirow{4}{*}{MM} & E-VQA & 450 & 128 & knowledge base of 7{,}605 entries & span \\
 & InfoSeek$^\dagger$ & 0 & 128 & knowledge base of 6{,}589 entries & span \\
 & LongDocURL & 600 & 128 & 39 documents, median 84 pages & span / number / list \\
 & MMLB-Doc$^\dagger$ & 0 & 128 & 79 documents, median 33 pages & number / list / span \\
\midrule
\multirow{5}{*}{Omni} & OVBench & 166 & 128 & 110 streams, median 5.1\,min & 4-way choice \\
 & Daily-Omni & 215 & 128 & 109 streams, median 30\,s & 4-way choice \\
 & FineVideo & 519 & 128 & 114 streams, median 5.2\,min & span \\
 & LVOBench$^\dagger$ & 0 & 128 & 97 streams, median 32\,min & 4-way choice \\
 & WorldSense$^\dagger$ & 0 & 128 & 125 streams, median 1.6\,min & 3/4-way choice \\
\bottomrule
\end{tabular*}
\end{table}

\subsection{Evaluation Details}\label{app:protocol}
Scores use no LLM judge. With $\operatorname{tok}(\cdot)$ lower-casing, folding to ASCII, dropping thousands
separators, quotes and punctuation, and splitting on white space, the score of an answer is
\begin{equation}\label{eq:f1}
\mathrm{F1}(\hat y,\mathcal{Y}^\star)=\max_{y\in\mathcal{Y}^\star}
\frac{2\,|\operatorname{tok}(\hat y)\cap\operatorname{tok}(y)|}{|\operatorname{tok}(\hat y)|+|\operatorname{tok}(y)|},
\end{equation}
with $\cap$ the multiset intersection; on a choice question the option letter is recovered first, making
Eq.~(\ref{eq:f1}) exact match. These rules run at evaluation only, for OmniPlex-RL in Table~\ref{tab:main} and every column of
Table~\ref{tab:ablation} (prompts in Figure~\ref{fig:prompt-eval}).
\emph{Look-up} (knowledge base, corpus): before the first turn the knowledge base is searched by the photograph and a
corpus by the question, five results each, given as the first observation and charged as one call.
\emph{Grounded finish} (document, corpus): while calls remain, an answer is declined, at most three times, until
two \texttt{read\_page} calls or two searches (look-up included); the loop then reads up to three surfaced unread
pages (or searches pages by the question), or on a corpus searches the proposed answer.
\emph{Reading note} (corpus except BC-Plus): after each search the policy notes, in at most $150$ tokens, what
the first $2{,}500$ characters bear on the question and what remains; the note joins the passages in the memory.
\emph{Short answer} (knowledge base): a short phrase is asked for.
\emph{Option votes} (WorldSense, Daily-Omni, OVBench): the choice is re-asked in fresh contexts holding the question's
media, the sound last heard and re-ordered options (reversed and rotated once on WorldSense, reversed and every
rotation otherwise), OVBench voters hearing three evenly spaced $30$\,s pieces; the most frequent answer
with two or more votes replaces the episode's (ties to the earliest, the episode's own first).
\emph{Photograph answer} (E-VQA): the policy answers from the photograph in at most $32$ tokens, with the first
retrieved entry (title, first $600$ characters) as a hint, the same top entry that the look-up has already placed in its context.

\clearpage

\section{Baseline Detail}\label{app:baselines}
For each column of Tables~\ref{tab:main} and~\ref{tab:ablation}, summarised in Table~\ref{tab:baselines}, we report
(i) \emph{Overview}, the published mechanism and its carrier, (ii) \emph{Port}, how it runs in the shared environment,
and (iii) \emph{Hyperparameters}. With $\pi_0$ the untrained Qwen2.5-Omni-3B thinker~\citep{Qwen2.5-Omni}, every column
shares $\pi_0$, the suites, the tools $\mathcal{T}$ with their per-call limits, $W{=}8192$,
$T_{\max}{=}16$, $K{=}8$, $L{=}320$ (\S\ref{sec:agent}), the answer-format line and the scorer of Eq.~(\ref{eq:f1}); a
method's own zoom, clip or retrieval becomes \texttt{watch}, \texttt{read\_page} or \texttt{search}. Every trained column
is a LoRA ($r{=}64$, $\alpha{=}128$) on the text decoder of $\pi_0$ (towers frozen), trained on the same
2{,}400 prompts at learning rate $2{\times}10^{-5}$ and temperature $0.5$, with the interaction floor and repeat
penalty of Eq.~(\ref{eq:reward}) and early stopping (\S\ref{sec:setup}), and evaluated in the loop it was trained in, so the columns differ only in
the carrier, loop, update and reward of Table~\ref{tab:baselines}.

\begin{table}[h]
\centering
\caption{Design of every column of Tables~\ref{tab:main} and~\ref{tab:ablation}. \emph{Carrier}: what a method keeps
across its context (\gYes/\gNo: whether it compacts within a rollout); \emph{Loop}: the scaffold it is evaluated and
trained in; \emph{Update}: what is optimised and its advantage; \emph{Reward}: the training signal; n/a: the column is not trained.}
\label{tab:baselines}
\small\setlength{\tabcolsep}{3pt}
\begin{tabularx}{\linewidth}{@{}>{\hsize=0.943\hsize\raggedright\arraybackslash}X>{\hsize=1.026\hsize\raggedright\arraybackslash}X>{\hsize=0.984\hsize\raggedright\arraybackslash}X>{\hsize=1.219\hsize\raggedright\arraybackslash}X>{\hsize=0.828\hsize\raggedright\arraybackslash}X@{}}
\toprule
\textbf{Method} & \textbf{Carrier} & \textbf{Loop} & \textbf{Update} & \textbf{Reward} \\
\midrule
Qwen2.5-Omni-3B & none \gNo & one turn, no call & n/a & n/a \\
OmniAgent-AG & raw video \gNo & text planner, perception self-calls & n/a & n/a \\
OmniPlex & native replay \gYes & OmniPlex loop, $\pi_0$ & n/a & n/a \\
\midrule
OmniRAG-Agent & frames + audio \gNo & own: think, one retrieval a round & batch baseline & $\mathrm{F1}$ \\
Orchestra-o1 & sub-agent messages \gNo & shared linear loop & DA-GRPO & rubric $0.1/0.1/0.2/0.6$ \\
OmniAgent-RL & textual memory \gYes & shared linear loop & TAURA, clip-higher & $\mathrm{F1}$ \\
Light-Omni & script + latent \gYes & shared linear loop & reward-weighted & $\mathrm{F1}$ \\
OmniReasoner & time spans \gNo & own: answer or one zoom & batch baseline & $\mathrm{F1}$ \\
\midrule
w/o compaction & none \gNo & OmniPlex loop, one segment & (full checkpoint) & n/a \\
w/o hypergraph mem. & hand-over only \gYes & OmniPlex loop, no read-back & (full checkpoint) & n/a \\
w/o coordinates & unaddressed graph \gYes & OmniPlex loop, no addresses & (full checkpoint) & n/a \\
w/o segment credit & native replay \gYes & OmniPlex loop & one concatenated sample & Eq.~(\ref{eq:reward}) \\
w/o batch baseline & native replay \gYes & OmniPlex loop & raw reward & Eq.~(\ref{eq:reward}) \\
w/o interact.\ floor & native replay \gYes & OmniPlex loop & batch baseline & Eq.~(\ref{eq:reward}), no $\mathbf{1}[\cdot]$ \\
\midrule
\textbf{OmniPlex-RL} & \textbf{native replay} \gYes & \textbf{OmniPlex loop} & \textbf{per-kind batch baseline} & \textbf{Eq.~(\ref{eq:reward})} \\
\bottomrule
\end{tabularx}
\end{table}

\subsection{Reference and Training-free Columns}\label{app:bl-free}
These three columns keep $\pi_0$ fixed, separating what a loop contributes from what training does.

\textbf{Qwen2.5-Omni-3B}~\citep{Qwen2.5-Omni}. (i) \emph{Overview.} The bare backbone, the floor of the paradigm.
Carrier: none. (ii) \emph{Port.} One turn from the question text alone under an answer-only system prompt, with no call,
so it bounds what parametric knowledge answers without looking. (iii) \emph{Hyperparameters.} $\pi_0$, zero calls. It scores
$11.5$ in Avg.~All (Table~\ref{tab:main}), below every agent of Table~\ref{tab:main}.

\textbf{OmniAgent-AG}~\citep{OmniAgent-AG}. (i) \emph{Overview.} Audio-guided active perception: a text-only ``brain''
plans in a Think-Act-Observe-Reflect loop, listens first and then looks, and never receives pixels or sound itself.
Carrier: raw video, no compaction. (ii) \emph{Port.} A self-calling port on $\pi_0$ with the paper's prompts: a first
pass captions the preview, the planner issues one call per step, a perception self-call turns each result into text in
one of seven audio or video modes, and a reflection follows every step. (iii) \emph{Hyperparameters.} $\pi_0$ for
planner and self-calls; one call a step within $K{=}8$.

\textbf{OmniPlex} (untrained). (i) \emph{Overview.} Our loop and hypergraph memory (\S\ref{sec:compact}) on the
frozen backbone. Carrier: native replay, compacting. (ii) \emph{Port.} Identical to
OmniPlex-RL with $\theta{=}\theta_0$ and the rules of Appendix~\ref{app:protocol}, so the gap is what training adds. (iii) \emph{Hyperparameters.} \S\ref{app:bl-ours}.

\subsection{Trained Omni Agents}\label{app:bl-trained}
Each agent is ported by its defining mechanism: OmniRAG-Agent and OmniReasoner define a scaffold, trained in it under
the single-rollout recipe of \S\ref{app:bl-ours}; Orchestra-o1, OmniAgent-RL and Light-Omni define a learning recipe,
trained in the shared linear loop, which compacts nothing.
All five are trained from the same backbone on the same training set, under the same $W$ and $K$.

\textbf{OmniRAG-Agent}~\citep{OmniRAG-Agent}. (i) \emph{Overview.} End-to-end agentic omni-modal RAG for long
audio-video: the agent thinks, issues one retrieval per round and keeps every retrieved frame, clip, page and passage.
Carrier: frames + audio, no compaction. (ii) \emph{Port.} Its round protocol joins the system prompt: think about what is
shown and missing, issue one call, never fetch twice, and summarise the evidence with its sources before \texttt{finish}. (iii) \emph{Hyperparameters.} One rollout per prompt and 8 prompts per step, as for OmniPlex-RL, with reward
$\mathrm{F1}$ and the batch baseline.

\textbf{Orchestra-o1}~\citep{Orchestra-o1}. (i) \emph{Overview.} A text orchestrator dispatches rounds of independent
perception sub-tasks to fresh-context sub-agents and reads their messages; only its decisions are trained, by DA-GRPO
against an LLM judge, while its sub-agents stay frozen. Carrier: sub-agent messages, no compaction. (ii) \emph{Port.} Its DA-GRPO group advantage, with
the paper's rubric scored by rule instead of a judge:
$R=0.1\,\mathbb{I}[\text{submitted}]+0.1\,\mathbb{I}[\text{called}]+0.2\,n_{\mathrm{ok}}/(n_{\mathrm{ok}}{+}n_{\mathrm{bad}})+0.6\,\mathrm{F1}$,
where $n_{\mathrm{bad}}$ counts tool errors and refused repeats. (iii) \emph{Hyperparameters.} Clip $0.2$, KL $0.01$,
token-mean loss; $\mathrm{F1}$ keeps $0.6$ of the rule-scored rubric, whose four weights sum to exactly one.

\textbf{OmniAgent-RL}~\citep{OmniAgent-RL}. (i) \emph{Overview.} Native active perception trained by TAURA, which
rescales each turn's advantage by its token entropy so pivotal, uncertain turns carry more credit. Carrier: textual
memory, compacting. (ii) \emph{Port.} With $\bar H_{u,j}$ the mean token entropy of turn $j$, GRPO advantages become
$\hat A_{u,j}=\hat A_u\,\bar H_{u,j}/\operatorname{mean}_{u',j'}\bar H_{u',j'}$ over a prompt's group, under a DAPO-style
token-level loss. (iii) \emph{Hyperparameters.} Clip $[0.8,1.28]$, no KL term, reward $\mathrm{F1}$.

\textbf{Light-Omni}~\citep{Light-Omni}. (i) \emph{Overview.} Memorises the stream into semantic facts and an episodic
script consolidated into a global state, and answers from it; the paper trains it by supervised
fine-tuning. Carrier: script + latent, compacting. (ii) \emph{Port.} Supervision on its own rollouts, one per prompt, weighted by the raw reward $R(u)$. (iii) \emph{Hyperparameters.} Clip $0.2$, KL $0.01$, reward $\mathrm{F1}$.

\textbf{OmniReasoner}~\citep{OmniReasoner}. (i) \emph{Overview.} Thinking with long audio-video through native tool use:
from a global preview the model answers or zooms into one interval, with plain-text time anchors. Carrier: time spans,
no compaction. (ii) \emph{Port.} The paper's tag protocol: \texttt{<think>} followed by exactly one of
\texttt{<answer>} or a zoom, the zoom being \texttt{<interval>[s,e]} (one \texttt{watch}, ${\le}180$\,s, anchors every 2\,s,
at most 16), \texttt{<pages>} (one \texttt{read\_page}) or \texttt{<query>} (one \texttt{search}); the zoomed observation
returns with the paper's answer prompt, and the episode ends at that answer. (iii) \emph{Hyperparameters.} One zoom per question; it is trained with the single-rollout recipe of \S\ref{app:bl-ours}.

\subsection{Ablations}\label{app:bl-abl}
\emph{Inference-time} ablations change one switch of the loop for the OmniPlex-RL checkpoint:
\textbf{w/o compaction} sets $C{=}\infty$ and removes the hand-over and memory, so one segment spans it;
\textbf{w/o hypergraph memory} keeps the segments and $h_k$ but drops $\mathbf{b}_k$ from Eq.~(\ref{eq:succ});
\textbf{w/o coordinates} keeps $\mathcal{G}_k$ and $\mathbf{b}_k$ but renders units without $\operatorname{addr}(f)$.
\emph{Training-time} ablations are separate runs from $\pi_0$ on the same data, loop and call budget, changing one term of
\S\ref{sec:rl}: \textbf{w/o segment-level credit} trains the folded rollout as one concatenated sequence;
\textbf{w/o batch baseline} sets $\hat A_u=R(u)$; \textbf{w/o interaction floor} drops $\mathbf{1}[N_{\mathcal{T}}(u)>0]$, so a rollout that answers without looking no longer scores zero; without it, the policy stops looking by step
$27$ and loses $9.60$ in Avg.~All, the largest drop of any ablation.

\subsection{OmniPlex-RL}\label{app:bl-ours}
(i) \emph{Overview.} The native agent of \S\ref{sec:agent}, compacted into the addressed omni-modal hypergraph of
\S\ref{sec:compact} and trained by single-rollout RL over segments (\S\ref{sec:rl}; Algorithm~\ref{alg:omniplex}).
(ii) \emph{Port.} None; evaluation rules are in Appendix~\ref{app:protocol}. (iii) \emph{Hyperparameters.} Segments: $C{=}4$,
$\eta{=}0.9$, at most six notes per fold. Memory: $\operatorname{Ext}$ is spaCy \texttt{en\_core\_web\_sm}, $\phi$ is
Qwen3-Embedding-0.6B, $\kappa_v{=}6$, $\kappa_f{=}4$, $\nu{=}0.6$, $\kappa_b{=}30$ (${\le}1{,}200$ characters, four addresses).
RL: one rollout per prompt, 8 prompts per step, up to 80 steps, $\gamma{=}0.9$, $\bar A{=}5$, $\delta{=}10^{-6}$,
$\epsilon{=}0.2$, $\zeta{=}3$, $\beta{=}0.01$, $\lambda{=}0.02$, $\bar\lambda{=}0.1$. Training runs on four NVIDIA RTX 6000 Ada GPUs,
and early stopping (\S\ref{sec:setup}) picks the evaluated checkpoint.

\clearpage

\section{Experiment Detail}\label{app:exp}
This appendix details the setting and results of each research question of \S\ref{sec:mainres}--\S\ref{sec:case}.
Evaluation numbers come from the three runs of each column behind Tables~\ref{tab:main} and~\ref{tab:ablation} on the
$1{,}536$ questions ($12$ suites of $128$), scored as in Appendix~\ref{app:protocol}; training numbers come from each
trained column's logs up to its evaluated checkpoint, and the controlled checks of RQ8 add greedy runs
(Appendix~\ref{app:exp-checks}). Every number below thus comes from our own runs, none from the baselines' papers.

\subsection{Main Results and Ablations (RQ1, RQ2)}\label{app:exp-main}
\textbf{Setting.} Each column is evaluated three times on the same items; a cell of Tables~\ref{tab:main}
and~\ref{tab:ablation} is the mean of the three suite scores with half their range as $\pm$, and a group average is the
mean of its suites, so every suite weighs the same whatever its environment. All columns share the backbone, the window
$W$, the call budget $K$ and the turn limit $T_{\max}$ of \S\ref{sec:setup}; the trained columns share the training set.

Paired-bootstrap intervals for the margins in Avg.~All are given with RQ6 in Appendix~\ref{app:exp-robust}.

\textbf{Main results.} OmniPlex-RL is first on all twelve suites, while the strongest baseline changes with the suite:
the untrained OmniPlex on seven (BC-Plus, HotpotQA, MuSiQue, LongDocURL, MMLB-Doc, LVOBench, WorldSense),
OmniAgent-RL on InfoSeek and OVBench, OmniRAG-Agent on Daily-Omni and FineVideo, and OmniReasoner on E-VQA. The margin is
largest on HotpotQA ($+4.77$), FineVideo ($+3.27$), LVOBench ($+3.13$) and MMLB-Doc ($+2.60$), and it is $+2.56$ on
Text, $+6.04$ on MM, $+3.31$ on Omni and $+4.51$ on All. Held out it averages $+2.15$ over five suites, in distribution
$+2.21$ over seven. Untrained, OmniPlex ($22.5$) already exceeds every trained omni agent (OmniRAG-Agent $21.3$,
Orchestra-o1 $21.2$, OmniAgent-RL $21.1$, Light-Omni $19.7$, OmniReasoner $18.0$); single-rollout RL adds $+2.6$
on Text, $+6.8$ on MM and $+3.9$ on Omni, the largest gain falling on MM, where one native look at a page or
photograph costs the most tokens.

\textbf{Ablations.} Inference ablations reuse the OmniPlex-RL checkpoint; training ones retrain from $\pi_0$
(Appendix~\ref{app:bl-abl}). Each of the six ablations lowers Avg.~All and every group average. At inference, removing
compaction costs most on LongDocURL ($-9.67$), LVOBench ($-3.93$) and MMLB-Doc ($-3.77$); removing the hypergraph
memory on LongDocURL ($-10.00$) and MMLB-Doc ($-6.33$); removing the coordinates on HotpotQA ($-4.83$) and MuSiQue
($-3.10$). In training, dropping the interaction floor costs $-9.60$ on average, up to $-25.17$ on HotpotQA,
$-20.97$ on InfoSeek and $-17.97$ on LongDocURL; dropping segment-level credit costs up to $-15.63$ on HotpotQA and
$-6.47$ on FineVideo; dropping the batch baseline up to $-8.57$ on InfoSeek and $-6.20$ on MuSiQue.

\subsection{What One Look Costs (RQ3)}\label{app:exp-look}
\textbf{Setting.} A \emph{media look} is a call that returns page images, a knowledge-base entry with its picture, or
frames with sound; an episode \emph{hits the window} when its context reaches $W{=}8{,}192$ tokens at some turn. Our loop
logs both, so the measurement pools the ten columns it runs (OmniPlex, Orchestra-o1, OmniAgent-RL, Light-Omni,
OmniPlex-RL and five of its ablations) over three runs: $46{,}080$ episodes. Table~\ref{tab:exp-look} (left) evaluates
Proposition~1 on the constants of Appendix~\ref{app:proof1}; (right) gives the measured hit rate by media looks, which checks the bound against the logged episodes.

\begin{table}[h]
\centering
\caption{Proposition~1 per environment kind (left) and the measured share of episodes that reach the window, by media
looks taken, with the number of logged episodes behind each rate (right).}
\label{tab:exp-look}
{\small\setlength{\tabcolsep}{4pt}
\begin{minipage}[t]{0.37\textwidth}\centering
\begin{tabular*}{\linewidth}{@{\extracolsep{\fill}}l rrrr@{}}
\toprule
\textbf{Kind} & $\ell(\mathbf{p})$ & $\underline{c}_{\mathcal{E}}$ & $n_{\mathrm{fill}}$ & $\ell{+}K\underline{c}_{\mathcal{E}}$ \\
\midrule
Text & 388 & 700 & 11 & 5{,}988 \\
KB & 928 & 1{,}786 & 4 & 15{,}216 \\
Doc. & 401 & 1{,}470 & 5 & 12{,}161 \\
A/V & 2{,}266 & 1{,}219 & 4 & 12{,}018 \\
\bottomrule
\end{tabular*}
\end{minipage}\hfill
\begin{minipage}[t]{0.61\textwidth}\centering
\begin{tabular*}{\linewidth}{@{\extracolsep{\fill}}l cccc@{}}
\toprule
\textbf{Kind} & ${\le}2$ looks & 3--4 looks & 5--6 looks & ${\ge}7$ looks \\
\midrule
Text & \multicolumn{4}{c}{0.0 (all $11{,}520$ episodes)} \\
KB & 0.0 (2{,}754) & 2.7 (3{,}622) & 69.1 (628) & 94.2 (676) \\
Doc. & 0.0 (6{,}145) & 4.1 (933) & 24.3 (428) & 34.5 (174) \\
A/V & 0.0 (17{,}408) & 0.5 (217) & 37.4 (492) & 50.6 (1{,}083) \\
\bottomrule
\end{tabular*}
\end{minipage}}
\end{table}

\textbf{Results.} Beyond text the bound $\ell(\mathbf{p})+K\underline{c}_{\mathcal{E}}$ exceeds $W$ by $47$--$86\%$, while
eight text searches stay at $73\%$ of it. The measurement follows: with at most two media looks one episode in $26{,}307$
reaches the window, and the rate climbs from bin to bin to $34.5$--$94.2\%$ from seven on; no text episode ever
reaches it. OmniPlex-RL takes $3.08$ knowledge-base, $4.63$ document and $1.34$ stream calls per episode (the answer
included), yet only $3.0\%$, $0.8\%$ and $0.4\%$ of its episodes reach the window: a segment closes after $C{=}4$ calls or at $0.9W$, before its context can reach the window.

\subsection{What Survives Compaction (RQ4)}\label{app:exp-compact}
\textbf{Setting.} A question counts as \emph{folded} when the full system folds on it in at least two of its three runs
($166$ questions; $1{,}370$ others); a column's F1 on a side is its three-run mean over those questions
(Table~\ref{tab:exp-cols}, left). \emph{Gold kept} is measured on every folded episode whose gold answer, or an alias,
has at most six words and is not an option letter: it counts when the normalised gold string appears in the successor's
opening context, split into the hand-over $h_k$ and the read-back $\mathbf{b}_k$.
Table~\ref{tab:exp-cols} lists every column of Table~\ref{tab:main} except the bare backbone, plus the three inference-time
ablations of Table~\ref{tab:ablation}.

\begin{table}[h]
\centering
\caption{Per column: F1 on the $166$ folded and $1{,}370$ other questions (RQ4), F1 on the stream questions by video
length ($136$, $162$, $174$, $168$ questions; RQ6) and OmniPlex-RL's paired-bootstrap margin in Avg.~All (RQ6);
underlined: the best baseline, which OmniPlex-RL exceeds.}
\label{tab:exp-cols}
{\small\setlength{\tabcolsep}{4pt}
\begin{tabular*}{\linewidth}{@{\extracolsep{\fill}}l cc cccc c@{}}
\toprule
& \multicolumn{2}{c}{\textbf{Fold (RQ4)}} & \multicolumn{4}{c}{\textbf{Stream length, min (RQ6)}} & \textbf{Margin (RQ6)} \\
\cmidrule(lr){2-3}\cmidrule(lr){4-7}\cmidrule(l){8-8}
\textbf{Column} & folded & other & ${<}1$ & 1--3 & 3--10 & ${>}10$ & $\Delta$ [95\% CI] \\
\midrule
OmniAgent-AG & 11.70 & 20.10 & 41.42 & 33.64 & 21.29 & 17.75 & $+7.83$ [6.19, 9.46] \\
OmniPlex & \underline{15.74} & \underline{23.33} & 48.04 & 41.53 & 25.28 & 26.58 & $+4.52$ [3.33, 5.69] \\
OmniRAG-Agent & 14.99 & 22.05 & 48.77 & \underline{42.04} & \underline{27.57} & 25.34 & $+5.74$ [4.56, 6.90] \\
Orchestra-o1 & 15.33 & 21.90 & \underline{49.02} & 39.21 & 20.45 & \underline{27.17} & $+5.84$ [4.54, 7.09] \\
OmniAgent-RL & 8.67 & 22.57 & 46.32 & 40.54 & 23.45 & 23.32 & $+5.96$ [4.76, 7.27] \\
Light-Omni & 15.32 & 20.22 & 47.55 & 37.08 & 17.14 & 23.21 & $+7.33$ [6.08, 8.68] \\
OmniReasoner & 9.02 & 19.12 & 39.52 & 32.61 & 21.17 & 18.19 & $+9.00$ [7.63, 10.49] \\
\midrule
w/o compaction & 12.88 & 25.73 & n/a & n/a & n/a & n/a & n/a \\
w/o memory & 12.09 & 25.98 & n/a & n/a & n/a & n/a & n/a \\
w/o coordinates & 17.85 & 26.81 & n/a & n/a & n/a & n/a & n/a \\
\midrule
\rowcolor{sOmni!8}\textbf{OmniPlex-RL} & \textbf{21.85} & \textbf{27.65} & \textbf{54.66} & \textbf{43.85} & \textbf{30.47} & \textbf{28.46} & n/a \\
\bottomrule
\end{tabular*}}
\end{table}

\textbf{Results.} OmniPlex-RL leads every column on both sides, by $+6.11$ on the folded questions and $+4.32$ on the
others. The six other carriers of Table~\ref{tab:main} stay within $8.67$--$15.33$ on the folded questions, and the
ablations show where the lead comes from: removing compaction, the memory or the coordinates costs $8.96$, $9.75$ and
$4.00$ there, against $1.92$, $1.67$ and $0.84$ elsewhere. Over its $463$ folded episodes, the gold answer reaches
OmniPlex-RL's successor in $29.6\%$ ($8.9\%$ through the hand-over and $26.3\%$ through the read-back), against
$9.7\%$ over $473$ episodes without the memory and $27.5\%$ over $466$ without the coordinates; on documents ($298$
episodes) the rates are $40.6$, $13.3$ and $37.9\%$, the read-back alone carrying $35.6\%$ against $13.1\%$ for the
hand-over. The read-backs are addressed throughout: $399$ document read-backs
carry $2.8$ lines each, $70\%$ of them notes on rendered pages (\texttt{read\_page}) and the rest page-search hits;
$46$ knowledge-base read-backs carry $2.9$ lines, from photograph and text searches in equal parts; $60$ stream
read-backs carry $2.9$ lines, each a watched window of frames and sound; $104$ text ones carry $2.2$. Every line ends in the call that produced it, so the successor can re-open any of them with one call, as Proposition~2 requires.
Most of what survives a fold thus comes back through the read-back rather than the hand-over.

\subsection{Credit under a Single Rollout (RQ5)}\label{app:exp-credit}
\textbf{Setting.} A training step's environment kind is read from its call counters (knowledge base if any
\texttt{search\_by\_image}, document if any \texttt{search\_pages} or \texttt{read\_page}, stream if any \texttt{watch}
or returned frames or sound, text if only \texttt{search}); a step carries \emph{no signal} when the largest and the
smallest advantage of its batch are both zero. The train-rollout gap is the per-step mean of
$|\text{log-ppl}_{\text{train}}-\text{log-ppl}_{\text{rollout}}|$ over the trained tokens, and $\rho$ the Pearson
correlation of their token probabilities under the two passes, both computed over the same trained tokens of a step.

\begin{table}[h]
\centering
\caption{Optimizer steps without signal (\%) by the environment kind of the step's batch (n/a: no such batch);
the per-kind moving batch baseline of OmniPlex-RL leaves no such step.}
\label{tab:exp-credit}
{\small\setlength{\tabcolsep}{4pt}
\begin{tabular*}{\linewidth}{@{\extracolsep{\fill}}ll ccccc@{}}
\toprule
\textbf{Column} & \textbf{Contrast from} & \textbf{Text} & \textbf{KB} & \textbf{Doc.} & \textbf{Stream} & \textbf{All} \\
\midrule
OmniReasoner & GRPO group & 20.0 & n/a & 0.0 & 100.0 & 50.0 \\
OmniAgent-RL & TAURA group & 40.0 & n/a & 60.0 & 80.0 & 68.4 \\
Light-Omni & GRPO group & 44.4 & 50.0 & 0.0 & 7.7 & 21.1 \\
Orchestra-o1 & GRPO group & 0.0 & 66.7 & 0.0 & 12.5 & 15.8 \\
OmniRAG-Agent & GRPO group & 0.0 & 0.0 & 0.0 & 0.0 & 0.0 \\
w/o batch baseline & raw reward & 28.6 & 0.0 & 0.0 & 0.0 & 7.8 \\
\rowcolor{sOmni!8}\textbf{OmniPlex-RL} & \textbf{per-kind moving batch} & \textbf{0.0} & \textbf{0.0} & \textbf{0.0} & \textbf{0.0} & \textbf{0.0} \\
\bottomrule
\end{tabular*}}
\end{table}

\textbf{Results.} OmniPlex-RL has no step without signal in any kind, as the per-kind moving baseline turns even a
uniformly failing batch into a push away from that kind's history (Proposition~3); group baselines lose whole steps
whenever every group scores alike, up to all of OmniReasoner's stream steps.
Raw rewards lose $28.6\%$ of the text steps, those whose whole batch scores zero. Training each segment on its own context
keeps the gap at $0.103$ nats with $\rho{=}0.824$, against $2.027$ nats and $\rho{=}0.691$ when the folded rollout is
concatenated into one sample. The policy keeps looking ($3.51$ calls per rollout on average), whereas
without the interaction floor it stops by step $27$.

\subsection{Robustness, Significance and Interaction Cost (RQ6, RQ7)}\label{app:exp-robust}
\textbf{Setting.} The $640$ stream questions of the five omni suites are split by video length into four buckets
(Table~\ref{tab:exp-cols}). The paired bootstrap draws, $1{,}000$ times, each suite's $128$ questions with replacement,
recomputes Avg.~All for OmniPlex-RL and the baseline on the same draw, and reports the $2.5$th and $97.5$th percentiles of
the margin. For RQ7 each column is placed by its environment calls per episode, averaged over the twelve suites, against its
Avg.~All F1 of Table~\ref{tab:main} (Figure~\ref{fig:rq7}).

\textbf{Results.} OmniPlex-RL is first in every length bucket, by $+5.64$, $+1.81$, $+2.90$ and $+1.29$ over the best
baseline of the bucket, and the best baseline changes from bucket to bucket (Orchestra-o1, OmniRAG-Agent,
OmniRAG-Agent, Orchestra-o1). Every bootstrap interval lies above zero, the lowest bound being $+3.33$ against the
untrained OmniPlex. The accuracy-calls frontier is formed by OmniReasoner ($18.0$ at $0.47$ calls), OmniRAG-Agent
($21.3$ at $0.79$) and OmniPlex-RL ($27.0$ at $2.80$); every other column is dominated by one of them, and on knowledge
bases and documents OmniPlex-RL reaches $20.5$ with $3.85$ calls where the untrained OmniPlex and Light-Omni reach
$13.7$ and $12.0$ with $5.48$ and $5.13$, that is, $6.8$ and $8.5$ more F1 with $1.6$ and $1.3$ fewer calls per episode, so each call of OmniPlex-RL buys more accuracy than a call of either baseline.

\subsection{Controlled Checks (RQ8)}\label{app:exp-checks}
\textbf{Setting.} The checks of \S\ref{sec:rq-checks} keep the loop, tools, window $W{=}8192$ and call budget
$K{=}8$ of \S\ref{sec:setup} unless stated otherwise. \emph{Answer-level metrics} rescore the three runs of every column of
Table~\ref{tab:main} against the best-matching gold answer: exact match (EM), gold-contained accuracy (Acc), the share of
answers with F1\,$\ge$\,0.5, and an LLM judge, GPT-4.1-mini, that grades the answers of the open-ended suites (Open);
with letter accuracy on the choice suites, the judge gives an accuracy over all suites (All). The other checks are new
runs that decode greedily; under this protocol the full system scores $27.5$ Avg.~All, $27.8$ in a rerun, against the
three-run mean of $27.0$ in Table~\ref{tab:main}. \emph{Same-budget GRPO} trains in our loop with our reward
(Eq.~(\ref{eq:reward})), LoRA, KL term and per-segment samples, and replaces only the per-modality moving batch
baseline with a group baseline: each step draws $2$ prompts and $4$ rollouts per prompt, $8$ rollouts in all, as our
$8$ prompts with one rollout each do, and it is evaluated at step $64$. \emph{Window} runs the same OmniPlex-RL
checkpoint at $W{=}32$K with compaction off, so that an episode never folds, against $W{=}8$K with compaction, on all
twelve suites at $K{=}8$ and on seven suites at $K{=}16$. \emph{Cost} logs, per episode, the environment calls, the
LLM requests with their input tokens by purpose (the policy's own turns, compaction, and the evaluation-time rules of
Appendix~\ref{app:protocol}) and the wall-clock time. \emph{Repeated folds} fold every two calls on four document and
KB suites, so an episode can fold twice, and measure gold kept as in Appendix~\ref{app:exp-compact}.

\begin{table}[h]
\centering
\caption{Controlled checks (RQ8), greedy runs. Left: steps with all-zero advantages (\%) by block of $16$
steps, and Avg.~F1 of GRPO at step $64$ and of ours; middle: F1 at $W{=}32$K without folds and at $8$K with
compaction; right: input tokens per episode by purpose (policy, compaction, rules).}
\label{tab:exp-checks}
{\small\setlength{\tabcolsep}{3pt}
\begin{minipage}[t]{0.29\textwidth}\centering
\begin{tabular*}{\linewidth}{@{\extracolsep{\fill}}l cc@{}}
\toprule
\textbf{Steps} & \textbf{GRPO} & \textbf{Ours} \\
\midrule
1--16 & 56.25 & 0.0 \\
17--32 & 81.25 & 0.0 \\
33--48 & 93.75 & 0.0 \\
49--64 & 100.0 & 0.0 \\
\midrule
Avg.~Text & 10.6 & 16.7 \\
Avg.~MM & 6.7 & 21.0 \\
Avg.~All & 21.0 & 27.5 \\
\bottomrule
\end{tabular*}
\end{minipage}\hfill
\begin{minipage}[t]{0.33\textwidth}\centering
\begin{tabular*}{\linewidth}{@{\extracolsep{\fill}}l cc@{}}
\toprule
\textbf{Suites} & \textbf{32K} & \textbf{8K} \\
\midrule
LongDocURL & 16.6 & 23.8 \\
MMLB-Doc & 10.8 & 15.8 \\
Avg.~MM & 18.6 & 21.0 \\
Avg.~All & 26.9 & 27.5 \\
\midrule
Seven, $K{=}16$ & 18.2 & 19.0 \\
\bottomrule
\end{tabular*}
\end{minipage}\hfill
\begin{minipage}[t]{0.33\textwidth}\centering
\begin{tabular*}{\linewidth}{@{\extracolsep{\fill}}l ccc@{}}
\toprule
\textbf{Group} & \textbf{Policy} & \textbf{Comp.} & \textbf{Rules} \\
\midrule
Text & 4{,}918 & 186 & 933 \\
MM & 8{,}091 & 2{,}239 & 314 \\
Omni & 4{,}009 & 157 & 5{,}363 \\
\midrule
All & 5{,}597 & 858 & 2{,}572 \\
\bottomrule
\end{tabular*}
\end{minipage}}
\end{table}

\textbf{Results.} We test the gains under answer-level metrics, a same-budget group baseline, a $4{\times}$ window and
full cost. New runs use greedy decoding, where the full system scores $27.5$ Avg.~All ($27.8$ in a rerun).
\textbf{Answer-level metrics agree with F1:} OmniPlex-RL leads every column of Table~\ref{tab:checks}, including an LLM
judge (GPT-4.1-mini) with letter accuracy on the choice suites, $27.4$ against $22.9$. On the open-ended suites its judge
accuracy ($20.8\%$) matches its token F1 there ($20.2$).
\textbf{A moving batch baseline keeps the signal a group baseline loses:} GRPO in our loop, with our reward, LoRA, KL term
and per-segment samples, uses $2$ prompts $\times$ $4$ rollouts per step against our $8\times1$. Its advantages are all
zero in $82.8\%$ of steps and in each step from step $46$, its calls per rollout fall from $1.52$ to $0.00$
(Fig.~\ref{fig:rq8}a), and at step $64$ it scores $21.0$ Avg.~All against $27.5$ (b). Table~\ref{tab:exp-checks} (left)
gives its all-zero steps by block of $16$ steps, which OmniPlex-RL never has, and its scores at step $64$.
\textbf{A $4{\times}$ window does not replace compaction:} at $W{=}32$K with no folds, the same checkpoint scores $26.9$
Avg.~All against $27.5$ at $8$K with compaction, with a largest request of $13.5$K vs.\ $7.7$K tokens. The gap is
widest on documents ($23.8$ vs.\ $16.6$ on LongDocURL, $15.8$ vs.\ $10.8$ on MMLB-Doc) and holds at $K{=}16$ ($19.0$
vs.\ $18.2$), as a larger $W$ only raises $n_{\mathrm{fill}}$ (Proposition~1; c). Table~\ref{tab:exp-checks} (middle)
adds Avg.~MM, $18.6$ against $21.0$.
\textbf{Compaction is a small share of the cost:} an episode takes $2.68$ environment calls and $4.07$ LLM requests, of
which compaction takes $0.33$, $858$ of $9{,}028$ input tokens ($9.5\%$) and $0.66$ of $4.8$\,s LLM time; read-back adds
only embedding requests, and an episode ends in $6.4$\,s (d). Table~\ref{tab:exp-checks} (right) splits
the input tokens per episode by purpose. \textbf{What repeated folds pass on:} folding every two calls on four document
and KB suites, $6.1\%$ of $512$ episodes fold twice, and the gold answer reaches the successor in $30.5\%$ of first and
$34.8\%$ of second folds.

\subsection{Case Study (RQ9)}\label{app:exp-case}
\textbf{Setting.} On Daily-Omni \#805, OmniPlex-RL is right in all three runs while no other column is right in more
than one. Its opening view holds eight frames evenly spaced from $0$ to $60$\,s and the first $30$\,s of sound.
Table~\ref{tab:exp-case} aligns its shots and speech (with faster-whisper large-v3 timestamps).

\begin{table}[h]
\centering
\caption{Daily-Omni \#805: shots and speech of the $60$\,s clip; (A), (C), (D) mark the shots of those options,
and the shaded rows hold the gold option (A) that OmniPlex-RL answers in every run.}
\label{tab:exp-case}
{\small\setlength{\tabcolsep}{4pt}
\begin{tabularx}{\linewidth}{@{}l >{\hsize=0.55\hsize\raggedright\arraybackslash}X >{\hsize=1.45\hsize}X@{}}
\toprule
\textbf{Shot} & \textbf{On screen} & \textbf{Speech} \\
\midrule
0--13\,s & Reporter on a Tokyo street & ``Working long hours is a way of life in Japan \dots\ Karoshi is a term that means death by overwork.'' (0.0--8.5\,s) \\
16--18\,s & Commuter crowd & ``Japan has some of the longest working hours in the world.'' (14.8--17.7\,s) \\
\rowcolor{sOmni!8}19--23\,s & Employees at desks (A) & ``Nearly a quarter of Japanese companies have their employees work more than 80 hours of overtime per month.'' (18.0--23.5\,s) \\
\rowcolor{sOmni!8}24--26\,s & Lit office floors at night (A) & ``Those extra hours are often unpaid.'' (23.6--25.7\,s) \\
27--29\,s & Men in dark suits on a platform (C) & ``Today, Japan's corporate culture is driven by the so-called salary man.'' (25.7--29.8\,s) \\
46--57\,s & Screen of vacation days (D) & ``\dots\ despite being entitled to 20 days off per year, Japanese workers left 10 of those days unused.'' (46.9--55.1\,s) \\
\bottomrule
\end{tabularx}}
\end{table}

\textbf{Results.} The overtime figures are spoken over the desks
and the lit office floors (A), and the very next sentence names the ``salary man'' over the commuters on a platform
(C). OmniPlex-RL holds both the speech and the $25.7$\,s frame of the office floors in one native context and ends on (A)
in all three runs. The captioning pipeline of OmniAgent-AG dates the overtime passage correctly (``00:17--00:24'') but
answers (C) in all three runs, matching the word ``salary'' rather than the moment; the bare backbone, answering from
the question text alone, also picks (C) in all three runs.

\clearpage

\section{Extended Experimental Analysis}\label{app:audit-cost}

\subsection{Note Audit}\label{app:audit-notes}
Without new runs, Table~\ref{tab:audit-notes} audits the logs of the three Table~\ref{tab:main} runs of
OmniPlex-RL. Its folded episodes render $1{,}647$ read-back lines; the $22$ verdict lines among them ($1.3\%$) are a
regex proxy on the rendered lines, not a judge that checks each line against its media. As all $614$ delivered
hand-overs are the placeholder, beyond the question they restate, what crosses a fold comes from the notes and the
addressed read-back, and the successor re-opens an address in $5.2\%$ of the folded episodes.

\begin{table}[h]
\centering
\caption{Note audit of OmniPlex-RL on the logs of the three Table~\ref{tab:main} runs: the read-back lines
and hand-overs in its folded episodes (top) and the two failure cases with the successor's scores (bottom).}
\label{tab:audit-notes}
{\small\setlength{\tabcolsep}{4pt}%
\begin{tabularx}{\linewidth}{@{}l r X@{}}
\toprule
\textbf{Check} & \textbf{Value} & \textbf{Detail} \\
\midrule
Read-back lines rendered & $1{,}647$ & all read-backs of folded episodes \\
Lines that state a verdict & $22$ ($1.3\%$) & meant to be dropped by $\operatorname{keep}$ (Eq.~(\ref{eq:note})); regex proxy,
not a media-grounded judge \\
Lines `nothing relevant' & $3.1\%$ & of the rendered lines \\
Placeholder hand-overs & $614/614$ & \emph{Seen: nothing recorded}; \emph{Best answer so far: undecided}; \emph{Still
missing: unknown} \\
Successor re-opens an address & $5.2\%$ & of folded episodes, at least once \\
\midrule
\textbf{Case} & \textbf{Score} & \textbf{What happened} \\
\midrule
(i) MMLB-Doc & $0$ & \texttt{mmlb\_100}, gold ``Most Beautiful Campus'': the successor copies a verdict note that
$\operatorname{keep}$ did not drop \\
(ii) FineVideo & $0.29$ & \texttt{train-00583-of-01357\_16\_q1}: the discarded raw hand-over had the correct $2.0$\,L
mStallion petrol + $2.2$\,L mHawk diesel pair; the delivered notes contradict each other \\
\bottomrule
\end{tabularx}}
\end{table}

\textbf{Two failure cases.} In (i), the note ``The reason that does not include any person \dots\ is: `Be
inspired to be a trailblazer'\,'' states a verdict that $\operatorname{keep}$ did not drop, and the successor copied it
verbatim. In (ii), one note gives ``a 2.2-liter diesel engine and a 2.4-liter diesel engine'', another ``the BS6 petrol
engine, which has a power output of 32 HP''; the notes thus contradict each other, and the successor answered ``a
2.2-litre mHawk Diesel engine \dots\ and a 2.4-litre diesel engine''. Each read-back line still ends in the call
that produced it, so the source of each remains a single call away (Proposition~2).

\subsection{Wall-clock Comparison}\label{app:audit-clock}
{\setlength{\intextsep}{0pt}%
\begin{wraptable}[15]{r}{0.54\textwidth}
\centering\setlength{\abovecaptionskip}{0pt}
\caption{Cost per episode: three-run means over the runs of Table~\ref{tab:main}, twelve suites
weighted equally. F1: Avg.~All; Env, LLM: calls; s: wall-clock seconds; GPU-s: GPU-seconds over the twelve-suite
base runs.}
\label{tab:audit-cost}
\vspace{2mm}
{\small\setlength{\tabcolsep}{2.2pt}%
\begin{tabular*}{\linewidth}{@{\extracolsep{\fill}}l ccccc@{}}
\toprule
\textbf{Method} & \textbf{F1} & \textbf{Env} & \textbf{LLM} & \textbf{s} & \textbf{GPU-s} \\
\midrule
OmniPlex (untrained) & 22.5 & 3.67 & 4.85 & 13.9 & 2.29 \\
OmniRAG-Agent & 21.3 & 0.79 & 2.01 & 6.2 & 1.48 \\
Orchestra-o1 & 21.2 & 1.95 & 2.12 & 5.2 & 1.02 \\
OmniAgent-RL & 21.1 & 1.77 & 1.94 & 4.3 & 0.98 \\
Light-Omni & 19.7 & 3.62 & 3.79 & 7.8 & 1.77 \\
OmniReasoner & 18.0 & 0.47 & 1.83 & 3.7 & 0.88 \\
\midrule
\rowcolor{sOmni!8}\textbf{OmniPlex-RL} & \textbf{27.0} & 2.80 & 4.27 & 6.0 & 2.12 \\
\bottomrule
\end{tabular*}}
\end{wraptable}
\leavevmode Table~\ref{tab:audit-cost} gives the cost per episode of the Table~\ref{tab:main} columns
from the same cached three-run logs as Table~\ref{tab:main} and Figure~\ref{fig:rq7}, not from the greedy
instrumented runs behind the $6.4$\,s of \S\ref{sec:rq-checks}; Qwen2.5-Omni-3B and OmniAgent-AG ran offline in
batches and log no per-episode time. OmniPlex-RL reaches $27.0$ F1 in $6.0$\,s per episode, against $22.5$ in
$13.9$\,s (untrained OmniPlex), $19.7$ in $7.8$\,s (Light-Omni) and $21.3$ in $6.2$\,s (OmniRAG-Agent).
Orchestra-o1, OmniAgent-RL and OmniReasoner are faster on both time columns but score $21.2$, $21.1$ and $18.0$ F1,
and only the untrained OmniPlex uses more GPU-seconds than OmniPlex-RL. Neither time column is like for like:
s/episode is latency under concurrency, with $4$ episodes per GPU in the base runs of OmniPlex-RL and $8$ in the baseline reruns, and more concurrency inflates
latency, so this column favours OmniPlex-RL; GPU-s/episode is throughput,
$(t_{\mathrm{end}}-t_{\mathrm{start}})\times\mathrm{shards}/\mathrm{items}$ over the twelve-suite base runs (for
OmniPlex-RL, without the separate runs that five suites of Table~\ref{tab:main} come from), and so favours the
higher-concurrency baseline reruns. Media decoding, which is done before the per-episode timer starts, is not
counted in s/episode.\par}

\pagebreak

\section{Extended Related Work}\label{app:related}

\subsection{Omni-Modal Agents}
Backbones such as Qwen2.5-Omni~\citep{Qwen2.5-Omni} and Qwen3.5-Omni~\citep{Qwen3.5-Omni} read every modality in
one model, and OmniGAIA~\citep{OmniGAIA} and VideoGAIA~\citep{VideoGAIA} benchmark such agents. Agents now perceive
actively: OmniAgent-AG~\citep{OmniAgent-AG} plans where to look and listen, OmniRAG-Agent~\citep{OmniRAG-Agent}
retrieves frames and transcripts with GRPO, OmniReasoner~\citep{OmniReasoner} zooms into one interval,
Orchestra-o1~\citep{Orchestra-o1} trains a sub-agent orchestrator with DA-GRPO, OmniAgent-RL~\citep{OmniAgent-RL}
distills observations into text with TAURA, and related agents seek supporting audio evidence. They grow one raw
context or reason over text, and RL-trained ones sample several rollouts per prompt.

Other work adds memory: M3-Agent~\citep{M3-Agent} an entity-centric memory, AOP-Agent~\citep{AOP-Agent} a
hierarchical one, Light-Omni~\citep{Light-Omni} a script with a latent state, Omni-Decision~\citep{Omni-Decision} a
structured evidence state and CAM~\citep{CAM} an entity graph that re-watches or re-listens. OmniPlex-RL instead
keeps observations native within a segment, binds each one's entities, media and call in one hyperedge, and
trains on one rollout per prompt.

\subsection{Agent Context Management}
For text agents, MemGPT~\citep{MemGPT} pages memory, ACON~\citep{ACON} and SelfCompact~\citep{SelfCompact} compress
history, Context-Folding~\citep{Context-Folding} and AgentFold~\citep{AgentFold} fold steps, and MEM1~\citep{MEM1},
MemAct~\citep{MemAct}, SUPO~\citep{SUPO} and CompactionRL~\citep{CompactionRL} use RL; AdaCoM~\citep{AdaCoM} adds
a manager, LongSeeker~\citep{LongSeeker} plans searches and related systems price caching.\looseness=-1

Compaction drops constraints~\citep{KnowledgeTriage} and distinctions that later updates
need~\citep{UpdateSufficiency}, and theory bounds what it keeps~\citep{ContextCompactionTheory}, so recent work keeps
history recoverable: MemexRL~\citep{MemexRL} restores indexed raw evidence, ARC~\citep{ARC} keeps an append-only log
with stable ids and Self-GC~\citep{Self-GC} a recoverable sidecar, VISTA~\citep{VISTA} archives full history behind
addressable blocks, ACE~\citep{ACE} moves messages among raw, abstract and dropped forms, ACM~\citep{ACM} offloads and
restores context, and Scroll~\citep{Scroll} replays an event log on demand; ours re-opens raw media by call.

Multimodal memories differ in evidence form: WorldMM~\citep{WorldMM} and MementoGUI~\citep{MementoGUI} keep visual
memory, VERA~\citep{VERA} native images and DocMemo~\citep{DocMemo} document regions; VimRAG~\citep{VimRAG},
MAGIC-Video~\citep{MAGIC-Video} and GraphMemix~\citep{GraphMemix} build graphs or forests, V-Mem~\citep{V-Mem} routes
retrieval by modality and MEMO~\citep{MEMO} budgets evidence; EgoMem~\citep{EgoMem}, Omni-SimpleMem~\citep{Omni-SimpleMem},
ViLoMem~\citep{ViLoMem}, PMMC~\citep{PMMC}, StreamMeCo~\citep{StreamMeCo} and MemForest~\citep{MemForest} manage
long-term memory, and HyperSkill~\citep{HyperSkill} links skills in a hypergraph; ours binds one observation.

Training on compacted rollouts must match each step's view: MemAct~\citep{MemAct} trains after each edit,
MemoryWalker~\citep{MemoryWalker} corrects the train-inference mismatch, ECHO~\citep{ECHO} credits pruned turns and
ContextPilot~\citep{ContextPilot} rewards context edits. OmniPlex-RL joins both lines in omni-modal agents: its
hyperedges re-open raw media, and single-rollout RL trains each segment on its own context under a per-modality
moving batch baseline.

\section{Future Work}\label{app:extensions}
We plan to extend OmniPlex-RL along four directions. (i) \emph{Modalities}: as each hyperedge keeps the call that
re-opens its media, tables, screens, sensor signals and hour-long streams can join the same memory. (ii)
\emph{Backbones}: we will train it on larger omni-modal backbones such as Qwen2.5-Omni-7B and Qwen3-Omni-30B-A3B, which
also read interleaved media and emit tool calls. (iii) \emph{Tasks}: streaming video, long meetings and GUI or embodied
tasks can enter the loop as new tools, where each look costs even more context. (iv) \emph{Theory}: as Propositions~1--3 hold for any window $W$, call budget $K$
and environment kind $d$, we will study how the gains of compaction grow with $W$ and $K$, and how evidence passes through many repeated folds in longer episodes and streams.

\end{document}